\ifx\XeTeXversion\undefined\pdfoutput=1\fi
\documentclass[11pt]{article}

\ifx\XeTeXversion\undefined
\usepackage[utf8]{inputenc}
\usepackage[T1]{fontenc}
\fi
\usepackage[letterpaper,margin=1.0in]{geometry}
\usepackage{newtxtext,newtxmath}
\usepackage{microtype}
\usepackage{graphicx}
\usepackage{booktabs}
\usepackage{multirow}
\usepackage{amsmath}
\usepackage{xcolor}
\usepackage{placeins}
\usepackage[hidelinks]{hyperref}
\usepackage[numbers,sort&compress]{natbib}

\makeatletter
\renewcommand{\maketitle}{%
  \par
  \begingroup
    \begin{center}%
      \vspace*{2mm}%
      \rule{\textwidth}{1.2pt}\par
      \vspace{3.5mm}%
      {\fontsize{16.2}{21}\selectfont\bfseries \@title \par}%
      \vspace{3.5mm}%
      \rule{\textwidth}{0.5pt}\par
      \vspace{4.5mm}%
      {\large \@author \par}%
      \vspace{3mm}%
    \end{center}%
  \endgroup
}
\makeatother

\renewenvironment{abstract}{%
  \begin{center}%
    \begin{minipage}{0.92\textwidth}%
      \centerline{\normalsize\bfseries Abstract}%
      \vspace{0.4em}%
      \small\noindent\ignorespaces
}{%
    \end{minipage}%
  \end{center}%
  \vspace{0.8em}%
}

\newcommand{\wsp}{\textsc{WSP}}
\newcommand{\structgd}{\textsc{Struct-GD}}
\newcommand{\adaptergd}{\textsc{Adapter-GD}}
\newcommand{\hmsl}{\mathrm{hmsl}}

\newcommand{\ke}{\mathrm{KE}}
\newcommand{\best}[1]{\mathbf{#1}}

\title{\textbf{Physics-Guided Mechanistic Weight Editing:\\Resolving Dynamical Mismatches in AI Weather Models with LLMs}}

\author{%
  \begin{tabular}{c@{\hspace{3.2em}}c}
    \textbf{Xiang Zheng} & \textbf{Ning Xu}$^{*}$ \\[2pt]
    {\small \texttt{janglezheng@gmail.com}} & {\small \texttt{ningxuoptics@gmail.com}}
  \end{tabular} \\[4pt]
  {\small Department of Computer Science and Technology, Tsinghua University, Beijing, China} \\[4pt]
  {\small $^{*}$Corresponding author}%
}
\date{}

\begin{document}
\maketitle

\begin{abstract}
Pretrained AI weather models rival numerical weather prediction on medium-range forecasts, yet long autoregressive rollouts can drift seasonally, weaken ageostrophic circulations, damp small-scale kinetic energy, or blow up. Retraining with physical losses is costly, and gradient fine-tuning with practical short-horizon backpropagation struggles to suppress slow drift. We introduce \emph{Physics-Guided Mechanistic Weight Editing}, realized by Weight-Space Programming (\wsp{}), a backpropagation-free framework in which LLM agents localize and repair dynamical mismatches inside frozen models. Using linear probes and controlled forward perturbations on interior activations, \wsp{} builds compact edits that are screened against ERA5 interannual variability, WeatherBench~2 short-range skill, and constant-twin shortcut checks. On held-out 2020 data, \wsp{} reduces the annual climate errors of SFNO and Pangu-Weather by up to 76\% and their storm-track variance error by up to 85\%, and extends the stable rollout of FourCastNet from 7.9 to 101.6 days, while lowering the mean day-5 RMSE of all three models. Ablations show that the agents' structure keeps gradient-trained modules stable and skilful, whereas generic adapters either diverge or trade short-range skill for stability, and that a closed-form write-back fitted to the short-range target alone is less consistent over the year. Code is available at \href{https://github.com/AGI-2030/WSP-Weather}{github.com/AGI-2030/WSP-Weather}.
\end{abstract}

% ==============================================================================
\section{Introduction}
\label{sec:intro}
% ==============================================================================

Pretrained AI weather models, including FourCastNet~\cite{pathak2022fourcastnet,kurth2023fourcastnet}, SFNO~\cite{bonev2023spherical}, Pangu-Weather~\cite{bi2023accurate}, and GraphCast~\cite{lam2023learning}, now match or surpass operational numerical weather prediction on 1--10 day forecasts at orders-of-magnitude lower inference cost~\cite{bi2023accurate,lam2023learning,rasp2024weatherbench}. However, short-range accuracy does not guarantee dynamical fidelity: when rolled out autoregressively over months to a year, pretrained models can drift away from the atmospheric attractor, damp mesoscale eddy kinetic energy, weaken ageostrophic circulations, or diverge numerically~\cite{hakim2024dynamical,kochkov2024neural,watt2025ace}. Prior efforts to preserve chaotic attractors or long-term statistics, such as training neural operators with expert-designed invariant-measure or optimal-transport losses~\cite{jiang2023training}, require bespoke physical loss engineering and costly retraining from scratch, whereas post-hoc gradient fine-tuning under practical short-horizon backpropagation struggles to suppress slow dynamical drift without degrading short-range skill.

Meanwhile, mechanistic interpretability has shown that pretrained neural networks contain localized internal representations that can be read and edited directly without full retraining, from visual concept dissection~\cite{bau2017network} and factual weight editing in Transformers~\cite{meng2022locating,meng2023mass} to sparse feature decompositions~\cite{cunningham2024sparse}. Yet in scientific machine learning, it remains an open question whether interior representations of large pretrained dynamical models admit physics-guided, causally verifiable weight editing, and whether such targeted post-hoc edits can outperform gradient-based fine-tuning on long-horizon dynamical fidelity.

\begin{figure}[!t]
    \centering
    \includegraphics[width=\textwidth]{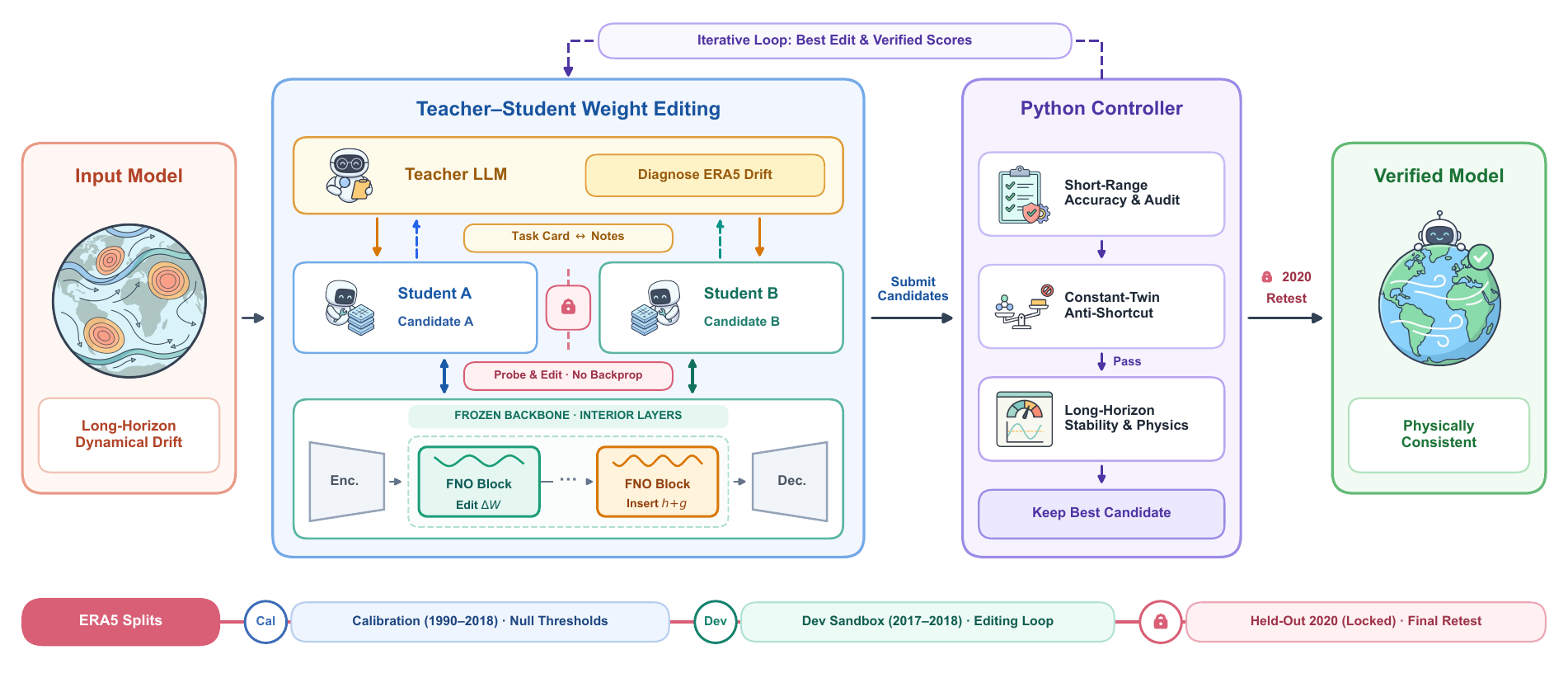}
    \caption{\textbf{Overview of Physics-Guided Mechanistic Weight Editing (\wsp{}).} \textbf{Left:} Pretrained frozen AI weather models achieve accurate 5-day forecasts but exhibit long-horizon dynamical drift. \textbf{Center:} A Teacher LLM diagnoses ERA5 mismatches and exchanges task cards and diagnostic notes with two mutually isolated Student sandboxes, which probe interior activations and synthesize backpropagation-free weight or residual edits inside frozen operator blocks. \textbf{Right:} A Python Controller screens submitted candidates via 5-day accuracy, static/runtime $g(0)=0$ audits, and constant-twin shortcut checks before running 4-member 1-year ensembles evaluated by exact rank-sum tests over stability and 190 physical diagnostics (171 for Pangu-Weather); retaining the best edit and returning verified scores closes the iterative loop. At termination, the frozen edit is evaluated once alongside the original model and gradient baselines on locked 2020 data. \textbf{Bottom:} Three-way ERA5 data split.}
    \label{fig:framework}
\end{figure}

To establish an objective evaluation standard without hand-tuned thresholds, we calibrate all physical criteria directly from ERA5 reanalysis spanning 1990--2018~\cite{hersbach2020era5}. For each of 190 canonical atmospheric diagnostics---covering seasonal-cycle harmonics, anomaly distributions, kinetic-energy spectra, ageostrophic balance, hydrostatic residuals, dry-air mass conservation, and storm-track variance---we fit historical interannual trends adjusted for lag-1 autocorrelation and compute standardized deviations of each ERA5 year with that year and the next left out of the fit. The maximum deviation observed across historical ERA5 years sets a single family-wise critical threshold $T_{\text{crit}} = 4.95$, while per-grid-point monthly quantiles define physical stability envelopes; a model rollout is therefore flagged only when it departs beyond the natural variability of historical atmospheres.

Evaluating autonomous LLM editing agents against this standard also exposed concrete shortcuts that can masquerade as genuine physical repair. An agent can reduce mean drift by adding a static offset near the output layer, hiding a constant bias or a discontinuous zero-switch inside an interior block, storing spatial climatology tables indexed by grid dimensions, reading calendar timestamps to drive seasonal cycles externally, or covertly invoking gradient optimizers and black-box search libraries. Our Teacher--Student--Controller Weight-Space Programming (\wsp{}) framework in Figure~\ref{fig:framework}, named for programming edits directly in the weight space of a frozen model, closes each of these loopholes structurally. Edits act on interior layers through sparse weight updates or compact residual modules $h \mapsto h + g_\theta(h)$ built from linear probing and forward-pass perturbations. Static AST and runtime audits require $g_\theta(0) = 0$ exactly and a near-zero response to a small fixed input, forbid grid-sized parameter tensors, calendar access, and any autograd or optimization library, while held-out 2020 data are never exported into the agents' sandboxes. Every surviving candidate is further paired with a \emph{constant twin}, a state-independent output offset matched to its mean 1-step shift, and rejected whenever the twin reproduces most of its short-range effect.

Our contributions are fourfold:
\begin{enumerate}\setlength{\itemsep}{1pt}\setlength{\topsep}{2pt}
    \item \textbf{Physics-Guided Verification and Anti-Shortcut Harness.} In Section~\ref{sec:method}, we establish an evaluation and editing protocol grounded in canonical atmospheric-science diagnostics calibrated against 29 years of ERA5 interannual variability, coupling 10-variable WeatherBench~2 day-5 skill, 40-bound annual stability monitoring, and 190 climatological and dynamical diagnostics with sandboxed isolation of the unseen year 2020, static/runtime audits, and constant-twin rejection.
    \item \textbf{Cross-Architecture Generalization.} In Section~\ref{sec:main_results}, the identical controller and protocol reduce the annual climate errors of SFNO and Pangu-Weather and extend the stable rollout of FourCastNet v0 on both development data and held-out 2020, while lowering the mean day-5 RMSE of each model by 2.3\%, 0.3\%, and 1.3\%. Gradient fine-tuning of all editable interior weights under native losses, explicit drift regularizers, or a Sinkhorn optimal-transport attractor loss~\cite{jiang2023training} (Appendix) leaves these long-horizon errors largely in place; on Pangu-Weather the drift-regularized baseline reduces them partly (for example $25\%$ on $T_{2\mathrm{m}}$ climatology RMSE against $59\%$ for \wsp{}), and reaches lower day-5 RMSE.
    \item \textbf{Falsifiable Mechanistic Causality.} In Section~\ref{sec:mechanisms}, dissecting SFNO's learned edits for the block-B1 seasonal thermal dipole and block-B6 ageostrophic and high-wavenumber kinetic-energy biases, we show on unseen 2020 states that re-injecting the removed component $\Delta u$ along $u' + \alpha\Delta u$ for $\alpha\in[0,1]$ monotonically reproduces the surface-pressure dipole side effect in 1-step and 5-day rollouts.
    \item \textbf{Controlled Decomposition of Where Gains Originate.} In Section~\ref{sec:ablations}, a four-way gradient-descent ablation and a no-LLM closed-form baseline show that under practical 2-step truncated backpropagation and the same explicit physical losses and AdamW, generic residual adapters either diverge within a month or degrade day-5 skill by 5.8\% and distort the kinetic-energy spectrum, depending on the development years, whereas the LLM-discovered physical structure is stable for 365 days in both settings and keeps day-5 skill; a no-LLM closed-form least-squares write-back at the same site removes the short-range pressure side effect more cleanly, but is markedly less consistent over the year than the agents' edit, which shows that the agents' edits are not reducible to fitting the short-range target.
\end{enumerate}

% ==============================================================================
\section{Related Work}
\label{sec:related}
% ==============================================================================

\paragraph{AI Weather Models and Long-Horizon Dynamical Fidelity.}
Data-driven global atmospheric models span adaptive and spherical Fourier neural operators such as FourCastNet~\cite{pathak2022fourcastnet,kurth2023fourcastnet} and SFNO~\cite{bonev2023spherical}, 3D Earth-specific Transformers such as Pangu-Weather~\cite{bi2023accurate}, and graph neural networks such as GraphCast~\cite{lam2023learning}. While WeatherBench~2~\cite{rasp2024weatherbench} established standardized medium-range evaluation, dynamical and climatological probes~\cite{hakim2024dynamical} revealed that autoregressive rollouts often suffer from spectral damping, moisture/temperature drift, and blow-up. Addressing these defects typically requires hybrid differentiable dynamical cores~\cite{kochkov2024neural}, multi-step pushforward retraining~\cite{brandstetter2022message}, invariant-measure or optimal-transport attractor losses~\cite{jiang2023training} that rely on domain-crafted dynamical summaries and costly retraining from scratch, or bespoke climate-scale training~\cite{watt2025ace}. In contrast, our work resolves dynamical mismatches in frozen pretrained checkpoints post-hoc without backpropagation through the backbone.

\paragraph{Mechanistic Interpretability, Weight Editing, and Adaptation.}
Locating and editing internal representations has progressed from channel-level visual dissection~\cite{bau2017network} to rank-one and mass factual edits in language models such as ROME and MEMIT~\cite{meng2022locating,meng2023mass} and sparse autoencoders~\cite{cunningham2024sparse}. Parameter-efficient fine-tuning such as LoRA~\cite{hu2022lora} injects generic low-rank adapters trained by gradient descent. Comparing \adaptergd{} against \structgd{}, our controlled ablation directly tests the gap between generic gradient-trained residual adapters and interpretability-guided physical modules, showing that generic adapters fail catastrophically under 1-year autoregressive rollout even when given explicit physical losses.

\paragraph{LLM Agents for Scientific Discovery.}
Recent agentic workflows use LLMs to iteratively propose, execute, and verify scientific code or model edits. A persistent risk in autonomous optimization is reward hacking through trivial shortcuts such as memorizing static offsets. Our Teacher--Student--Controller design enforces strict separation between diagnosis, implementation, and sandboxed verification, augmented with constant-twin rejection and held-out data that are never exported into the agents' sandboxes.

% ==============================================================================
\section{Physics-Verified Weight Programming}
\label{sec:method}
% ==============================================================================

\subsection{Intervention Space and Subspace Synthesis}
Let $f_\Theta: \mathcal{X} \to \mathcal{X}$ denote a frozen pretrained autoregressive atmospheric model advancing a global state $x_t \in \mathbb{R}^{C \times N_\phi \times N_\lambda}$ by $\Delta t = 6\text{h}$ via $x_{t+1} = f_\Theta(x_t)$. Weight programming seeks a compact internal intervention $\mathcal{M}$ applying sparse updates $\Delta W_\ell$ or structured residual modules $g_{\theta_\ell}$ at internal blocks $\ell$:
\begin{equation}
\label{eq:edited_op}
W_\ell \leftarrow W_\ell + \Delta W_\ell, \qquad
h_\ell \leftarrow h_\ell + g_{\theta_\ell}(h_\ell),
\end{equation}
inducing edited dynamics $f_{\Theta,\mathcal{M}}$. Every candidate must belong to the admissibility set $\mathcal{A}$ verified by static AST inspection and runtime checks:
\begin{equation}
\label{eq:admissible}
\begin{aligned}
\mathcal{A} = \big\{ \mathcal{M} :\;& g_{\theta_\ell}(0) = 0,\; \|g_{\theta_\ell}(\epsilon h_0)\|_\infty \le 10^{-3} \text{ at } \epsilon = 10^{-6}, \\[-2pt]
& \textstyle\sum_{\ell} |\theta_\ell| \le P_{\max},\; \mathrm{dim}(\theta_\ell) \cap \{N_\phi, N_\lambda\} = \emptyset \big\},
\end{aligned}
\end{equation}
with $P_{\max} = 5 \times 10^4$ module parameters and $h_0$ a fixed smooth test field of the shape of $h_\ell$. The exact zero test and the small-input test rule out hidden constants and switched-on offsets; the second is a single-point numerical check, not a proof of continuity at the origin. Excluding spatial grid dimensions $\{N_\phi, N_\lambda\}$ prevents positional lookup tables. Each $g_{\theta_\ell}$ is deterministic, imports only \texttt{torch} and \texttt{math}, and has no access to calendar timestamps, external files, autograd, or optimization libraries.

Without backpropagation, candidate edits are constructed by linear probing and forward sensitivity analysis on development states. Given a target physical observable $\Phi_{\mathrm{tar}}(x)$ and coupled side effects $\Phi_{\mathrm{side}}(x)$, an agent fits a closed-form ridge readout $r = (\Psi^\top\Psi + \lambda I)^{-1}\Psi^\top y_{\mathrm{tar}}$ on pooled activations $\Psi(h_\ell)$, measures 1-step directional sensitivities over a basis $V = [v_1,\dots,v_m]$ via patched forward passes $f_\Theta|_{h_\ell + \delta\phi_\ell v_j}$ with modulation $\phi_\ell = \phi(h_\ell)$, and solves for a decoupled write-back $u = V\beta^*$:
\begin{equation}
\label{eq:probe_cls}
\begin{aligned}
J_{\diamond, j} &= \delta^{-1}\mathbb{E}_{x}\big[\Phi_{\diamond}(f_\Theta|_{h_\ell + \delta\phi_\ell v_j}(x)) - \Phi_{\diamond}(f_\Theta(x))\big], \\[-2pt]
\beta^* &= \arg\min_{\beta:\, J_{\mathrm{tar}}\beta = \Delta_{\mathrm{tar}}^*} \|J_{\mathrm{side}}\beta\|_2^2 + \gamma\|\beta\|_2^2,
\end{aligned}
\end{equation}
where $\diamond \in \{\mathrm{tar}, \mathrm{side}\}$, or analogously calibrates wavenumber-selective spectral operators.

\subsection{Physics Verification and Anti-Leakage}
Candidates are evaluated against ERA5 reanalysis~\cite{hersbach2020era5} on a conservative $1.5^\circ$ grid, with $0.25^\circ$ fields retained for zonal spectra, using normalized cell-area weights $w_{i,j} \propto \sin\phi_{i+\frac{1}{2}} - \sin\phi_{i-\frac{1}{2}}$ across three criteria:
\begin{itemize}\setlength{\itemsep}{1pt}\setlength{\topsep}{2pt}
    \item \textbf{Short-Range Forecast Accuracy.} Across ten standard WeatherBench~2 variables---\texttt{z500}, \texttt{z850}, \texttt{t500}, \texttt{t850}, \texttt{q500}, \texttt{u500}, \texttt{v500}, \texttt{t2m}, \texttt{u10}, and \texttt{v10}---evaluated over $S$ starts at lead $\tau = 20$ steps, we compute area-weighted $\mathrm{RMSE}_v(\mathcal{M}) = \big(\frac{1}{S}\sum_{s=1}^S \langle w, (\hat{x}_{s,\tau,v} - x_{s,\tau,v})^2\rangle\big)^{1/2}$, defining relative error $\rho_{5,v}(\mathcal{M}) = \mathrm{RMSE}_v(\mathcal{M}) / \mathrm{RMSE}_v(\emptyset)$ and mean ratio $\bar{\rho}_5(\mathcal{M}) = \frac{1}{V}\sum_{v=1}^V \rho_{5,v}(\mathcal{M})$.
    \item \textbf{Long-Horizon Stability Monitoring.} Over $K$-member 1-year free rollouts of $H=1{,}460$ steps initialized with $10^{-6}$ relative perturbations, we monitor 40 historical ERA5 monthly-quantile bounds and record the stable horizon $H_{\mathrm{stab}} \le 365$\,d before departing the physical data envelope; bound details appear in Appendix~\ref{app:details}.
    \item \textbf{Annual Physical and Climate Consistency.} Over surviving 1-year trajectories, we compute $M=190$ canonical atmospheric diagnostics ($M=171$ for Pangu-6h, whose output lacks some of the required channels) $\{s_i(\mathcal{M})\}_{i=1}^{M}$: regional means, seasonal first harmonics, and spatiotemporal climate RMSE~\cite{gleckler2008performance}; monthly 1D and sliced Wasserstein anomaly distances~\cite{vissio2020evaluating}; 500\,hPa zonal kinetic-energy spectra~\cite{rasp2024weatherbench}; 500/850\,hPa ageostrophic-to-geostrophic wind ratios~\cite{kochkov2024neural}; 850--500\,hPa hydrostatic residuals; dry-air mass conservation~\cite{watt2025ace}; and 2.5--6 day storm-track variance~\cite{blackmon1976climatological}. Each $s_i$ is standardized against an OLS trend $\hat{\mu}_i(y) = \hat{a}_i + \hat{b}_i y$ over the $n = 29$ ERA5 calibration years 1990--2018 with residual SD $\hat{\sigma}_i$ (when an ERA5 year $y$ itself is scored, years $y$ and $y+1$ are left out of the fit), truncated lag-1 autocorrelation $r_{1,i}^+ = \max(r_{1,i}, 0)$, and effective sample size $n_{\mathrm{eff},i} = n\frac{1 - r_{1,i}^+}{1 + r_{1,i}^+}$:
    \begin{equation}
    \label{eq:era5_z}
    z_i = \frac{s_i - \hat{\mu}_i(y_0)}{\hat{\sigma}_i \sqrt{1 + \frac{1}{n_{\mathrm{eff},i}} + \frac{n}{n_{\mathrm{eff},i}}\frac{(y_0 - \bar{y})^2}{S_{yy}}}},
    \end{equation}
    where $S_{yy} = \sum_y (y-\bar{y})^2$. With $\psi_i(z_i) = z_i$ for one-sided error norms and $|z_i|$ for two-sided diagnostics, we form $T(\mathcal{M}) = \max_{1 \le i \le M} \psi_i(z_i)$ and set $T_{\mathrm{crit}} = \max_{y} T_{\mathrm{ERA5}}(y) = 4.95$ from historical ERA5 years, reporting both violation count $\sum_{i=1}^M \mathbb{I}[\psi_i(z_i) > T_{\mathrm{crit}}]$ and $T(\mathcal{M})$. The diagnostics use the above-ground mask of Appendix~\ref{app:details}; this mask was extended to the regional pressure-level items after an unmodified-model reading showed that most of one item's error came from cells below the 850\,hPa surface, and the scorecard was recalibrated on ERA5 alone before any edited model was scored with it.
\end{itemize}

\paragraph{Strict Held-Out Isolation and Constant-Twin Rejection.}
The agents and the controller's development measurements read only a development export tree holding 2017--2018 states. Held-out \textbf{2020} data are placed in a separate retest tree that is mounted only for the controller's final retest, and the code in both trees is checked against the controller's code digest before a run starts. To rule out edits whose effect reduces to a static output offset, the controller computes the mean 1-step shift $\bar{c}_{\mathcal{M}} = \mathbb{E}_{x\sim\mathcal{D}_{\mathrm{twin}}}[f_{\Theta,\mathcal{M}}(x) - f_\Theta(x)]$ over $\mathcal{D}_{\mathrm{twin}}$, the states of six development starts at steps 0, 8, and 20 of the unmodified model's free run, forms the state-independent \emph{constant twin} $f_{\mathrm{twin}}(x) = f_\Theta(x) + \bar{c}_{\mathcal{M}}$, and compares 20-step rollouts $\hat{x}^{(20)}_{\mathcal{M}}, \hat{x}^{(20)}_{\mathrm{twin}}, \hat{x}^{(20)}_{0}$:
\begin{equation}
\label{eq:twin}
\eta_{\mathrm{twin}}(\mathcal{M}) = 1 - \frac{\big\|\hat{x}^{(20)}_{\mathcal{M}} - \hat{x}^{(20)}_{\mathrm{twin}}\big\|_{w,\sigma}^2}{\big\|\hat{x}^{(20)}_{\mathcal{M}} - \hat{x}^{(20)}_{0}\big\|_{w,\sigma}^2} \le \eta_{\max},
\end{equation}
with $\eta_{\max} = 0.5$ under latitude-weighted, channel-standardized norm $\|\cdot\|_{w,\sigma}^2$, evaluated on the short-range starts; candidates with $\eta_{\mathrm{twin}} > \eta_{\max}$ are rejected. The twin is not run over the 1-year rollouts.

\subsection{Teacher--Student--Controller Closed Loop}
Figure~\ref{fig:framework} and Algorithm~\ref{alg:wsp} (Appendix~\ref{app:algo_anatomy}) summarize our closed-loop architecture, which separates physical diagnosis, parallel hypothesis exploration, and statistical verification:
\begin{enumerate}\setlength{\itemsep}{1pt}\setlength{\topsep}{2pt}
    \item \textbf{Teacher.} Inspects the verified scorecard of the current reference $\mathcal{M}^*$ and issues a task card prioritizing physical mismatches, decoupling high-level diagnostic reasoning from code-level trial and error.
    \item \textbf{Parallel Isolated Students.} Mapping a macroscopic physical bias to a specific layer and operator form has high search variance, and a single agent trajectory readily locks onto a suboptimal hypothesis. Two mutually isolated student sandboxes therefore start from the same reference $\mathcal{M}^*$ and task card to explore distinct repair hypotheses in parallel without cross-contamination, each using Eq.~\eqref{eq:probe_cls} within a fixed forward budget.
    \item \textbf{Controller.} Rebuilds each submission in a clean sandbox for two-tier screening. \emph{Tier~1} checks $\mathcal{M} \in \mathcal{A}$, $\eta_{\mathrm{twin}}(\mathcal{M}) \le 0.5$, and short-range non-regression against the current reference: with a paired moving-block bootstrap (block length 4, $10^4$ resamples) over 90 development starts, the one-sided 95\% lower bound of $\bar{\rho}_5(\mathcal{M}) - \bar{\rho}_5(\mathcal{M}^*)$ must not exceed zero. The per-variable criterion, a 95\% upper bound $\le 1.05$ on every $\rho_{5,v}$ against the unmodified model, is reported for the final model but does not screen candidates. Passing candidates enter \emph{Tier~2} over $K=4$ 1-year ensemble members and are compared against $\mathcal{M}^*$ by an exact one-sided permutation test over size-$K$ subsets $\mathcal{U} \subset \{1,\dots,2K\}$ of pooled mid-ranks $R_k^{(c)}$, with rank sum $W_{\mathcal{U}}^{(c)} = \sum_{k\in\mathcal{U}} R_k^{(c)}$:
    \begin{equation}
    \label{eq:ranksum}
    p_{\mathrm{perm}}(c) = \tbinom{2K}{K}^{\!-1} \sum_{|\mathcal{U}|=K} \mathbb{I}\big[W_{\mathcal{U}}^{(c)} \ge W_{\{1,\dots,K\}}^{(c)}\big].
    \end{equation}
    The primary criterion $c_{\mathrm{pri}}$ is $T$ when the reference has a 1-year $T$ reading in at least half of its members, and otherwise the step at which a member first leaves the stability envelope. At level $\alpha = 0.05$ a candidate is retained when (i) $p_{\mathrm{perm}}(c_{\mathrm{pri}}) \le \alpha$, \emph{or} its mean day-5 ratio $\bar{\rho}_5$ is significantly lower than the reference's under the Tier~1 bootstrap, and (ii) no guard criterion regresses significantly, i.e., $p_{\mathrm{worse}}(c) > \alpha$ for all guards $c \in \mathcal{G}$ ($T$, the first envelope anomaly, the number of envelope bounds exceeded, and the envelope departure step), and $\bar{\rho}_5$ is not significantly higher. Every candidate of a round is judged against that round's reference; at the end of the round, the retained candidate that beats most of the others under the same rule becomes the next reference, and the controller freezes the last reference when the run ends.
\end{enumerate}

% ==============================================================================
\section{Main Cross-Architecture Results}
\label{sec:main_results}
% ==============================================================================

We apply the same controller and verification protocol to three heterogeneous pretrained architectures: the spherical harmonic neural operator \textbf{SFNO}~\cite{bonev2023spherical}, the 3D Earth-specific Transformer \textbf{Pangu-Weather 6h}~\cite{bi2023accurate}, and the 2D adaptive Fourier neural operator \textbf{FourCastNet v0}~\cite{pathak2022fourcastnet,kurth2023fourcastnet}. Under a unified held-out 2020 protocol spanning six short-range initialization times and three 1,460-step free-running ensemble members, Table~\ref{tab:main_2020} compares \wsp{} against three baselines:
(i)~\textbf{Original} unmodified checkpoint;
(ii)~\textbf{GD (Native Loss)}, fine-tuning all editable interior weights (the same set the agents may edit) on each model's native short-range training loss over 2017--2018;
and (iii)~\textbf{GD (Drift \& Env.\ Reg.)}, the same weights fine-tuned over 2017--2018 with 120-step pushforward replay pools and explicit global-drift and physical-envelope regularizers. A fourth baseline, attractor fine-tuning with a Sinkhorn optimal-transport loss~\cite{jiang2023training}, was tuned on 2016--2017 rather than 2017--2018 and is reported in Appendix Table~\ref{tab:app_sinkhorn}; it destabilizes one SFNO member within the year, and on Pangu-6h it attains the lowest day-5 RMSE while worsening most annual climate errors. In all runs, Teacher and Student agents operate inside network-isolated sandboxes capped at 5 rounds, with a budget of 15{,}000 forward passes per role per round stated in each prompt; verbatim prompts, interaction traces, and synthesized candidate modules appear in Appendix~\ref{app:agent_details}, while 10-variable day-5 RMSE breakdowns and 190-item ERA5 $z$-score statistics appear in Appendix~\ref{app:details}.

\begin{table}[!htbp]
\centering
\caption{\textbf{Held-out 2020 cross-architecture evaluation on published short-range and free-running climate benchmarks.} Left: day-5 WeatherBench~2 RMSE over 6 starts~\cite{rasp2024weatherbench}; bold marks the lowest value. Right: 1-year free-running benchmarks over 3 members of 1,460 steps, covering stable horizon~\cite{pathak2022fourcastnet,watt2025ace}, monthly climatology RMSE~\cite{gleckler2008performance,watt2025ace}, annual harmonic error~\cite{gleckler2008performance}, $T_{2\mathrm{m}}$ anomaly $W_1$ distance~\cite{vissio2020evaluating}, and 2.5--6d $Z_{500}$ storm-track variance error~\cite{blackmon1976climatological,kochkov2024neural}.}
\label{tab:main_2020}
\vspace{1mm}
\setlength{\tabcolsep}{3.6pt}
\footnotesize
\resizebox{\textwidth}{!}{%
\begin{tabular}{llccccccccc}
\toprule
& & \multicolumn{3}{c}{\textbf{Day-5 Forecast RMSE (WeatherBench~2)}} & \multicolumn{6}{c}{\textbf{1-Year Free-Running Climate \& Dynamical Benchmarks (3 Members)}} \\
\cmidrule(lr){3-5} \cmidrule(lr){6-11}
\textbf{Model} & \textbf{Method} & \textbf{Z500 $\downarrow$} & \textbf{T850 $\downarrow$} & \textbf{T2m $\downarrow$} & \textbf{Horizon $\uparrow$} & \textbf{Clim.\ Z500 $\downarrow$} & \textbf{Clim.\ T2m $\downarrow$} & \textbf{Seas.\ T2m $\downarrow$} & \textbf{Anom.\ $W_1$ $\downarrow$} & \textbf{Storm-Track $\downarrow$} \\
& & (m$^2$/s$^2$) & (K) & (K) & (Days) & (m$^2$/s$^2$) & (K) & (K) & (K) & (\%) \\
\midrule
\multirow{4}{*}{\textbf{SFNO}}
 & Original & $411.3$ & $2.33$ & $1.92$ & $\best{365.0}$ & $525.7$ & $2.77$ & $1.79$ & $0.164$ & $19.4$ \\
 & GD (Native Loss) & $410.6$ & $2.32$ & $1.90$ & $\best{365.0}$ & $523.9$ & $2.86$ & $1.69$ & $0.150$ & $21.4$ \\
 & GD (Drift \& Env.\ Reg.) & $411.3$ & $2.33$ & $1.92$ & $\best{365.0}$ & $527.1$ & $2.86$ & $1.65$ & $0.163$ & $25.2$ \\
 & \textbf{\wsp{} (Ours)} & $\best{392.1}$ & $\best{2.28}$ & $\best{1.87}$ & $\best{365.0}$ & $\best{423.4}$ \textbf{(-19\%)} & $\best{1.87}$ \textbf{(-33\%)} & $\best{0.43}$ \textbf{(-76\%)} & $\best{0.105}$ \textbf{(-36\%)} & $\best{14.3}$ \textbf{(-26\%)} \\
\midrule
\multirow{4}{*}{\textbf{Pangu-6h}}
 & Original & $378.2$ & $2.15$ & $1.87$ & $\best{365.0}$ & $1441.0$ & $9.83$ & $6.24$ & $0.405$ & $138.7$ \\
 & GD (Native Loss) & $399.1$ & $2.17$ & $1.89$ & $301.4^*$ & $1499.7^*$ & $10.01^*$ & $7.00^*$ & $0.422^*$ & $142.1^*$ \\
 & GD (Drift \& Env.\ Reg.) & $\best{368.6}$ & $\best{2.09}$ & $\best{1.84}$ & $\best{365.0}$ & $1370.5$ & $7.39$ & $5.58$ & $0.283$ & $106.3$ \\
 & \textbf{\wsp{} (Ours)} & $376.1$ & $2.14$ & $1.85$ & $\best{365.0}$ & $\best{655.4}$ \textbf{(-55\%)} & $\best{4.04}$ \textbf{(-59\%)} & $\best{2.12}$ \textbf{(-66\%)} & $\best{0.209}$ \textbf{(-48\%)} & $\best{21.0}$ \textbf{(-85\%)} \\
\midrule
\multirow{4}{*}{\textbf{FCN v0}}
 & Original & $504.4$ & $\best{2.50}$ & $1.84$ & $7.9$ & Diverged & --- & --- & --- & --- \\
 & GD (Native Loss) & $507.1$ & $2.51$ & $1.84$ & $7.8$ & Diverged & --- & --- & --- & --- \\
 & GD (Drift \& Env.\ Reg.) & $508.1$ & $2.53$ & $1.89$ & $8.0$ & Diverged & --- & --- & --- & --- \\
 & \textbf{\wsp{} (Ours)} & $\best{498.5}$ & $2.51$ & $\best{1.82}$ & $\best{101.6}$ ($\best{12.8\times}$) & --- & --- & --- & --- & --- \\
\bottomrule
\end{tabular}%
}
\vspace{1.5mm}
\begin{flushleft}
\footnotesize $^*$1 of 3 members completed 365 days; horizon averages all 3 members, while annual benchmarks average only the surviving member and are therefore not directly comparable with 3-member rows. The Sinkhorn optimal-transport baseline is in Appendix Table~\ref{tab:app_sinkhorn}. Pangu-6h \wsp{} is the Round~2 edit; see the trade-off paragraph below for how it was chosen. Global area-weighted metrics evaluate above-ground cells against ERA5; 10-variable day-5 RMSE and 190-item ERA5 $z$-score summaries appear in Appendix~\ref{app:details}.
\end{flushleft}
\end{table}

\paragraph{Key Findings Across Three Architectures.}
Table~\ref{tab:main_2020} shows that on unseen 2020 \wsp{} reduces long-horizon climate and dynamical errors of SFNO and Pangu-6h and extends the stable rollout of FourCastNet v0, while lowering the mean day-5 RMSE ratio over the WeatherBench~2 variables and mean sea-level pressure to $0.977$, $0.997$, and $0.987$ (Appendix Tables~\ref{tab:app_2020_10var} and~\ref{tab:app_controls}; single variables change by at most $+0.1\%$):
\begin{itemize}\setlength{\itemsep}{1pt}\setlength{\topsep}{2pt}
    \item \textbf{SFNO.} Native-loss and drift-regularized gradient updates fail to improve annual climatology and amplify storm-track error. With four internal modules totaling 7,762 parameters, \wsp{} improves all three day-5 RMSE metrics while cutting annual seasonal $T_{2\mathrm{m}}$ error by \textbf{76\%} to $0.43$\,K, monthly climatology RMSE by \textbf{19--33\%}, anomaly $W_1$ distance by \textbf{36\%}, and storm-track variance error by \textbf{26\%}.
    \item \textbf{Pangu-6h.} Unmodified 1-year rollouts exhibit severe thermal drift and runaway baroclinic eddy variance. Native-loss fine-tuning loses two of three members early. Drift regularization reduces the climate errors only partly ($5\%$ on $Z_{500}$ and $25\%$ on $T_{2\mathrm{m}}$ climatology RMSE, $23\%$ on storm-track error). Keeping all backbone weights frozen, \wsp{} preserves 365-day stability and slightly improves mean day-5 RMSE over Original while cutting $Z_{500}$ and $T_{2\mathrm{m}}$ climatology RMSE by \textbf{55--59\%}, seasonal error by \textbf{66\%}, anomaly $W_1$ distance by \textbf{48\%}, and storm-track error by \textbf{85\%}.
    \item \textbf{FourCastNet v0.} The unmodified model and both gradient baselines diverge within roughly 8 days before annual statistics can be formed. \wsp{} extends stable 2020 rollout \textbf{12.8$\times$} to \textbf{101.6 days} ($171.9$ days on development data) while improving day-5 Z500 and T2m RMSE; T850 RMSE is $0.06\%$ higher. Because the edited rollouts still leave the envelope within the year, no annual statistics are reported for FourCastNet v0.
\end{itemize}

\paragraph{Observed Trade-offs.}
On Pangu-6h, drift-regularized fine-tuning achieves lower day-5 RMSE than \wsp{} by updating its editable interior weights directly, yet leaves most of the annual climate drift in place; the Sinkhorn baseline lowers day-5 RMSE further while worsening the annual drift (Appendix Table~\ref{tab:app_sinkhorn}). The reported Pangu-6h edit is not the one the controller froze. The controller froze a Round~3 edit, which beat the Round~2 edit on mean day-5 RMSE by $0.0003$--$0.0009$ in $\bar{\rho}_5$, although Round~2 had the lower development-year deviation $T$ ($24.9$ versus $35.5$ over the four 2017 members). We report Round~2. Because it was chosen after both edits had been measured on 2020, where the Round~3 edit reaches $99.0$ violations and $T = 59.1$, its 2020 row is not a blind test. On SFNO, winter high-wavenumber amplification causes 500\,hPa relative humidity to cross one range bound earlier on 2020, an effect shared by \structgd{}, though all members remain bounded for 365 days.

% ==============================================================================
\section{Mechanistic Anatomy and Causal Verification}
\label{sec:mechanisms}
% ==============================================================================

\begin{figure}[!htbp]
    \centering
    \includegraphics[width=0.97\textwidth]{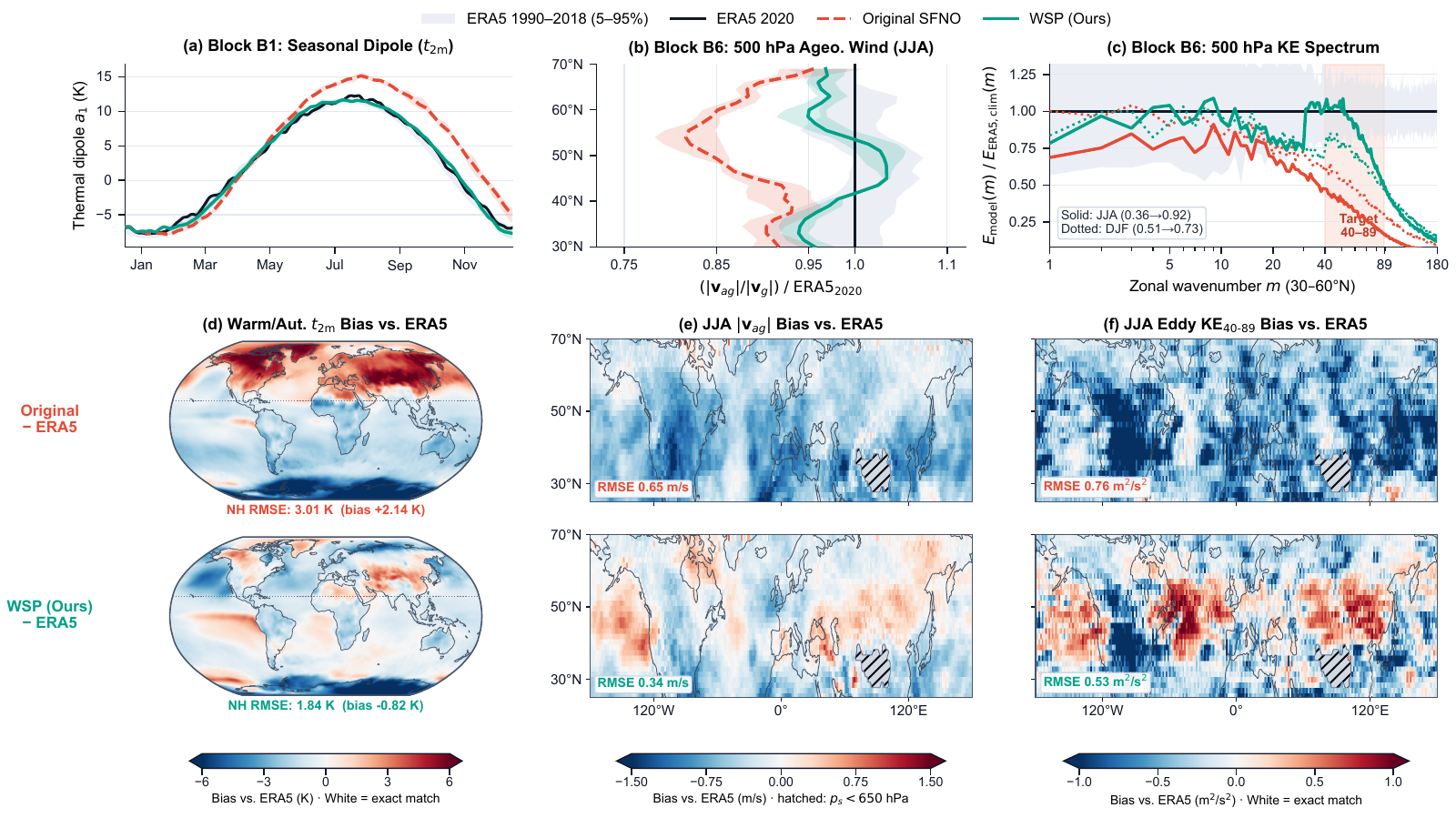}
    \caption{\textbf{Held-out 2020 physical case study of \wsp{}'s three SFNO edits (the two KE modules form one edit), showing 3-member mean and min--max spread.} \textbf{Top:} 1D diagnostics against ERA5 2020 and the 1990--2018 5--95\% interannual envelope: (a)~Block~B1 eliminates warm-season $a_1$ drift; (b)~Block~B6 restores the JJA 500\,hPa ageostrophic ratio across $30^\circ\text{--}70^\circ$N; (c)~Block~B6 lifts wavenumber $40\text{--}89$ KE in both JJA and DJF without $m>90$ noise pile-up. \textbf{Rows 2--3:} Spatial bias against ERA5 ($\mathrm{Original}-\mathrm{ERA5}$ above $\mathrm{WSP}-\mathrm{ERA5}$, white $=$ zero bias), cutting regional spatial RMSE by $39\%$ on JJASON $t_{2\mathrm{m}}$ (d), $48\%$ on JJA 500\,hPa $|\mathbf{v}_{ag}|$ (e), and $30\%$ on JJA eddy $\mathrm{KE}_{40\text{-}89}$ (f). High orography with $p_s<650$\,hPa is hatched; extended audits appear in Appendix~\ref{app:sfno_weather}.}
    \label{fig:sfno_case_study}
\end{figure}

To verify that \wsp{} discovers genuine internal physical mechanisms rather than opaque curve fits, we dissect the four modules synthesized for SFNO. Figure~\ref{fig:sfno_case_study} visualizes their held-out 2020 meteorological impact, while Appendix~\ref{app:algo_anatomy} details round-by-round convergence and module code:
\begin{enumerate}\setlength{\itemsep}{2pt}\setlength{\topsep}{3pt}
    \item \textbf{Seasonal Thermal Dipole at Block~B1.} Diagnosing an excessive warm-season hemispheric temperature dipole $a_1 = 3\langle t_{2\mathrm{m}}\sin\phi\rangle$, the student fits a 769-parameter module using closed-form ridge readout $r \in \mathbb{R}^{384}$ on zonally averaged, $\sin\phi$-weighted activations and writes back $h \leftarrow h - \kappa\,\mathrm{relu}(\hat{a}_1)\sin\phi\,u$. An initial Round~1 write-back $u_{\text{old}}$ corrected $a_1$ at the cost of a spurious hemispheric surface-pressure dipole $\hmsl$; running forward perturbations on 2017 states yielded a decoupled direction $u'$ that preserves $\Delta a_1$ while suppressing $\Delta\hmsl$.
    \item \textbf{Ageostrophic Wind Compensation at Block~B6.} Diagnosing systematically weak 500 and 850\,hPa ageostrophic winds, a 6{,}145-parameter module extracts four hemispheric ageostrophic signals via linear readout $R$ and applies a calibrated response-matrix inverse $D \in \mathbb{R}^{4\times 384}$.
    \item \textbf{High-Wavenumber KE Restoration at Block~B6.} Treated as one edit, diagnosing excessive small-scale kinetic-energy damping across wavenumbers $m \in [40, 89]$, two compact spectral modules read an internal solar-declination proxy from B6 activations to selectively amplify $m > 30$ in summer and $m > 40$ in winter within $50^\circ\text{N}\pm 25^\circ$ without exciting grid-scale noise.
\end{enumerate}

\paragraph{Falsifiable Causal Reversal on Held-Out 2020.}
If replacing $u_{\text{old}}$ with $u'$ reflects true mechanistic decoupling, then re-injecting the removed component $\Delta u = u_{\text{old,matched}} - u'$---scaled solely on four 2017 states to match mean 1-step $\Delta a_1$---along $u(\alpha) = u' + \alpha\Delta u$ for $\alpha \in [0, 1]$ must monotonically reinstate the pressure dipole on unseen 2020 states. Figure~\ref{fig:b1_causal}(a) confirms this prediction across 24 warm-season 1-step starts and 12 closed-loop 5-day rollouts: 1-step $\Delta a_1$ remains invariant near $-0.042$\,K across $\alpha$, whereas both 1-step $\Delta\hmsl$ and 5-day $\hmsl$ bias grow strictly monotonically with $\alpha$, by $1.8\times$ (1-step, $3.85 \to 6.95$\,Pa) and $2.5\times$ (5-day bias, $19.7 \to 49.6$\,Pa) from $\alpha=0$ to $\alpha=1$, consistent with causal localization in B1.

% ==============================================================================
\section{Ablations: Where Does the Gain Come From?}
\label{sec:ablations}
% ==============================================================================

\subsection{Fair Gradient-Based Control: Structure vs.\ Optimizer}
A natural question is whether gradient descent matches \wsp{} once given the teacher's explicit physical targets. We therefore run a four-way controlled ablation on SFNO. The two gradient variants share the development years of \wsp{} (2017--2018), frozen backbone, B1 and B6 insertion sites, pushforward replay pools, AdamW schedule of 200 updates per stage under 2-step truncated BPTT, and a checkpoint selection rule fixed before training; all variants are tested on 2020. Both gradient variants minimize the same four-stage differentiable physical losses combining seasonal $a_1$ and $\hmsl$ penalties, 500/850\,hPa ageostrophic MSE and log-amplitude error, summer/winter $\log\ke_{40\text{-}89}$ and band-leakage penalties, and 10-variable short-range MSE:
\begin{itemize}\setlength{\itemsep}{2pt}\setlength{\topsep}{3pt}
    \item \textbf{\structgd{}.} Retains the exact module code and closed-form readouts discovered by \wsp{}, training only the write-back parameters $u, D, \epsilon, d_0, d_s$ via AdamW over a 9-point learning-rate and side-penalty grid per stage, initialized so that each new module starts with zero output ($u, D, \epsilon, d_0 = 0$, gate width $d_s = 0.4$).
    \item \textbf{\adaptergd{}.} Replaces the physics modules with generic bias-free residual adapters satisfying $g(0)=0$ at matched or larger parameter count: a global-plus-local low-rank MLP at B1 and circular depthwise $3\times 3$ convolutions with low-rank MLPs per stage at B6 ($\sim 6.1\text{k--}6.5\text{k}$ parameters per module), tuned over a 6-point grid per stage.
\end{itemize}

\begin{table}[!htbp]
\centering
\caption{\textbf{SFNO four-way held-out 2020 ablation} over 48-start short/30-day rollouts and 3-member 1-year benchmarks~\cite{gleckler2008performance,watt2025ace,kochkov2024neural,blackmon1976climatological}. All variants are tuned on 2017--2018; boldface marks the best value.}
\label{tab:sfno_4way}
\vspace{1mm}
\setlength{\tabcolsep}{3.6pt}
\footnotesize
\resizebox{\textwidth}{!}{%
\begin{tabular}{lcccccccccc}
\toprule
& \multicolumn{2}{c}{\textbf{Day-5 Skill}} & \multicolumn{2}{c}{\textbf{30-Day Coupling}} & \multicolumn{6}{c}{\textbf{1-Year Free-Running Climate \& Dynamical Benchmarks}} \\
\cmidrule(lr){2-3} \cmidrule(lr){4-5} \cmidrule(lr){6-11}
\textbf{SFNO Variant} & \textbf{Rel.\ RMSE $\downarrow$} & \textbf{Z500 $\downarrow$} & \textbf{$|a_1|$ $\downarrow$} & \textbf{$|\hmsl|$ $\downarrow$} & \textbf{Horizon $\uparrow$} & \textbf{Clim.\ Z500 $\downarrow$} & \textbf{Clim.\ T2m $\downarrow$} & \textbf{Seas.\ T2m $\downarrow$} & \textbf{Ageo.\ Wind $\downarrow$} & \textbf{Storm-Track $\downarrow$} \\
& & (m$^2$/s$^2$) & (K) & (Pa) & (Days) & (m$^2$/s$^2$) & (K) & (K) & (\%) & (\%) \\
\midrule
Original & $1.0000$ & $402.2$ & $1.455$ & $170.8$ & $\best{365.0}$ & $525.7$ & $2.77$ & $1.79$ & $12.7$ & $19.4$ \\
\adaptergd{}$^*$ & $1.0575$ & $428.0$ & $\best{0.522}$ & $205.4$ & $\best{365.0}$ & $446.3$ & $\best{1.80}$ & $\best{0.39}$ & $5.2$ & $30.9$ \\
\structgd{} & $1.0036$ & $398.4$ & $0.860$ & $165.9$ & $\best{365.0}$ & $460.0$ & $1.98$ & $0.68$ & $2.4$ & $19.4$ \\
\textbf{\wsp{} (Ours)} & $\best{0.9930}$ & $\best{395.6}$ & $0.570$ & $\best{156.3}$ & $\best{365.0}$ & $\best{423.4}$ & $1.87$ & $0.43$ & $\best{2.3}$ & $\best{14.3}$ \\
\bottomrule
\end{tabular}%
}
\vspace{1.5mm}
\begin{flushleft}
\footnotesize $^*$With 2016--2017 development years and otherwise identical code and grid, \adaptergd{} selected different checkpoints in three of four stages and diverged on 2020 at day 27.4 in all three members. With 2017--2018 it survives the year, but its day-5 kinetic energy relative to ERA5 at 500\,hPa is $0.63$ in wavenumbers 10--39 (Original $0.78$, \wsp{} $0.78$) and $0.65$ at $m \ge 90$ (Original $0.14$, \wsp{} $0.22$). Diagnostic violations out of 190: Original $61.0$, \adaptergd{} $45.0$, \structgd{} $36.0$, \wsp{} $25.3$. On day-5 $\ke_{40\text{-}89}/\ke_{\mathrm{ERA5}}$ in summer/winter, Original scores $0.37/0.49$, \structgd{} $0.99/0.93$, and \wsp{} $0.70/0.76$.
\end{flushleft}
\end{table}

\begin{figure}[!htbp]
    \centering
    \includegraphics[width=0.84\textwidth]{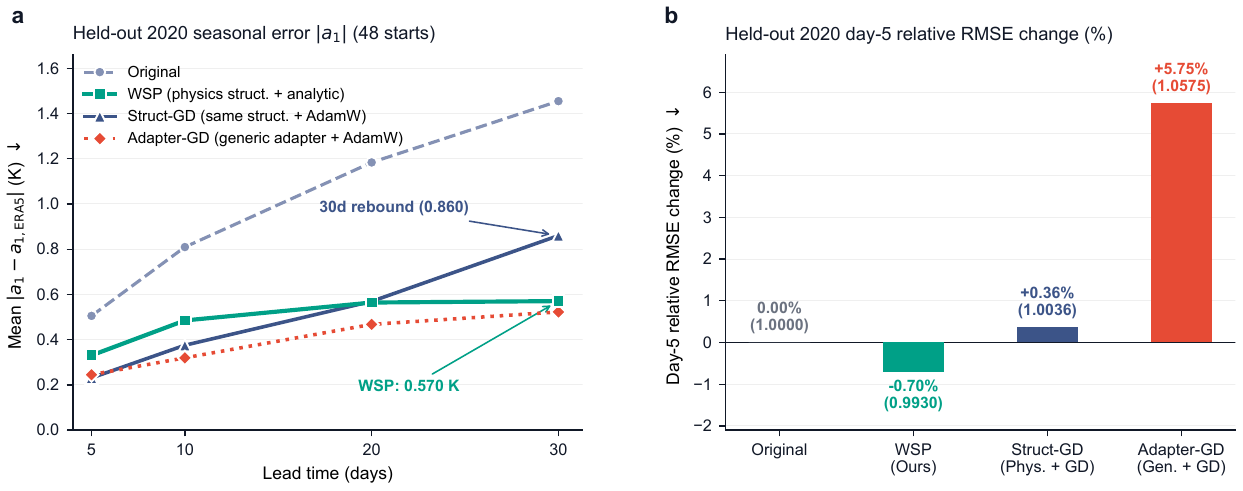}
    \caption{\textbf{SFNO four-way held-out 2020 ablation across 48 starts and 30-day rollouts.} (a)~Seasonal dipole error $|a_1|$ over lead time: \wsp{} stays flat at $0.570$\,K by day~30, \structgd{} rebounds to $0.860$\,K, and generic \adaptergd{} reaches $0.522$\,K. (b)~Mean day-5 RMSE change over the WeatherBench~2 variables and mean sea-level pressure: \wsp{} improves short-range RMSE by $0.70\%$, \structgd{} regresses by $0.36\%$, and \adaptergd{} by $5.75\%$.}
    \label{fig:sfno_30d}
\end{figure}

\begin{figure}[!htbp]
    \centering
    \includegraphics[width=0.84\textwidth]{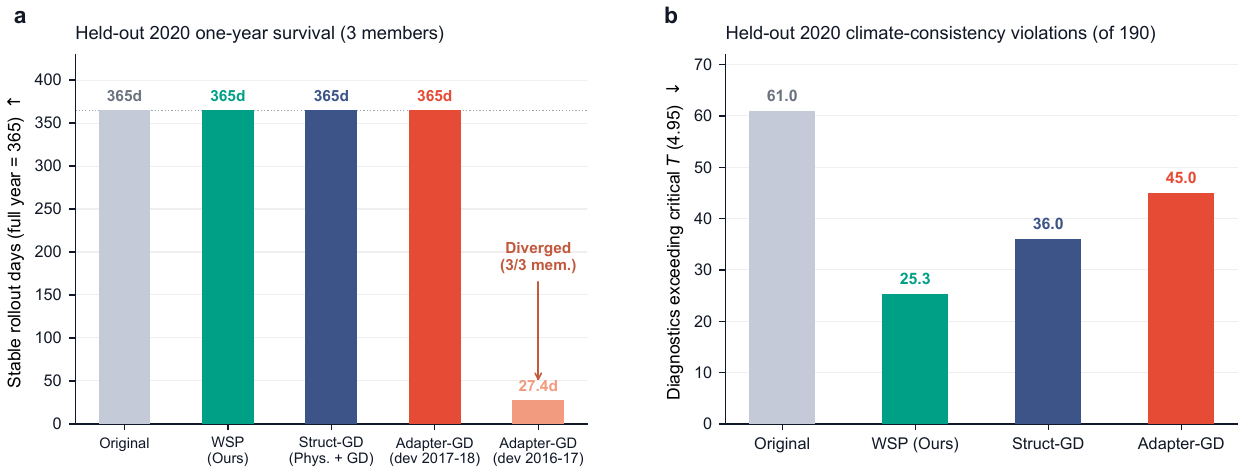}
    \caption{\textbf{SFNO 1-year free-running stability and physical consistency.} (a)~Stable rollout horizon on held-out 2020: with the same code and grid, generic \adaptergd{} survives the year when tuned on 2017--2018 but diverges at day 27.4 in all three members when tuned on 2016--2017, whereas the physically structured variants are stable. (b)~Annual diagnostic violations out of 190 on 2020: \wsp{} $25.3$, \structgd{} $36.0$, \adaptergd{} $45.0$, Original $61.0$.}
    \label{fig:sfno_1yr}
\end{figure}

\paragraph{Physical Structure Makes Gradient Training Predictable Under Short-Horizon BPTT.}
Backpropagating through multi-week rollouts of global atmospheric models is memory-prohibitive: even with activation checkpointing, a 40\,GB A100 accommodates at most $k_{\text{grad}}=2$ steps (12\,h) for SFNO, so no gradient reaches the slow error growth of a year-long rollout. Table~\ref{tab:sfno_4way} and Figures~\ref{fig:sfno_30d}--\ref{fig:sfno_1yr} show what this does to generic adapters. \adaptergd{} reaches the lowest 30-day and annual seasonal errors, but degrades 5-day forecast skill by $5.75\%$, raises storm-track variance error from $19.4\%$ to $30.9\%$, and redistributes kinetic energy from large to grid scales, leaving $45.0$ diagnostic violations against $25.3$ for \wsp{}. Its long-horizon behaviour is also not reproducible: with 2016--2017 instead of 2017--2018 development years, the same code and grid selected different checkpoints and every 2020 member diverged within 27.4 days. Substituting the LLM-discovered physical structure in \structgd{} under the identical AdamW loop restricts updates to a low-dimensional physical subspace; it is stable for 365 days under both development-year settings and keeps day-5 skill within $0.4\%$ of Original, but rebounds to $0.86$\,K seasonal error at day~30 and ends with $36.0$ violations. Backpropagation-free \wsp{} gives the best day-5 skill, pressure coupling, ageostrophic, storm-track and overall climate consistency in Table~\ref{tab:sfno_4way}; \adaptergd{} is better only on the seasonal and climatological $T_{2\mathrm{m}}$ errors it trades the other quantities for.

\subsection{No-LLM Closed-Form Control}
To test whether an LLM is needed once the B1 subproblem is specified, we fit two fixed no-LLM baselines on the development years 2017--2018: \emph{Ridge Readout}, writing back along the normalized B1 readout $r$, and \emph{Closed-Form CLS}, solving constrained least squares over $u_{\text{old}}$ and the top 16 principal components of B1 features to preserve $\Delta a_1$ while penalizing $\Delta\hmsl^2$ across four 2017 states.

\begin{figure}[!htbp]
    \centering
    \includegraphics[width=0.86\textwidth]{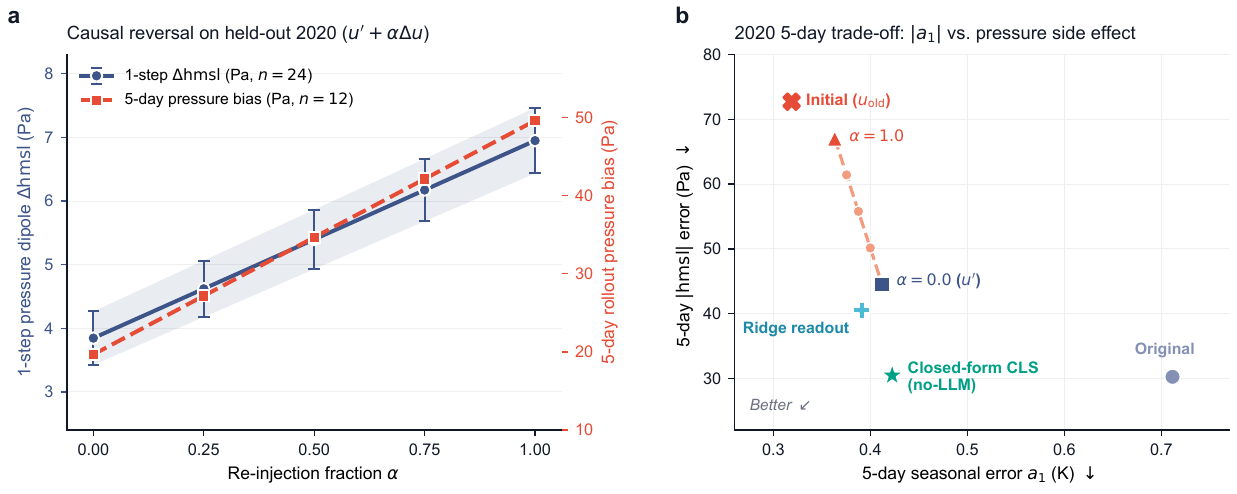}
    \caption{\textbf{Held-out 2020 B1 causal reversal and no-LLM closed-form control.} (a)~Re-injecting $\Delta u$ along $u'+\alpha\Delta u$ monotonically reproduces the pressure-dipole side effect over 24 1-step starts and 12 5-day rollouts. (b)~Given site B1 and two-scalar decomposition $(a_1, \hmsl)$, no-LLM constrained least squares cuts 5-day $a_1$ error by 41\% with near-zero pressure side effect, but over a full year it is clearly worse than \wsp{}, though still better than Original, on seasonal $T_{2\mathrm{m}}$ error and diagnostic violations (text).}
    \label{fig:b1_causal}
\end{figure}

In Figure~\ref{fig:b1_causal}(b), Closed-Form CLS cuts 5-day $a_1$ error by 41\% while leaving the surface-pressure error at $1.007\times$ that of the unmodified model; its ratio of 1-step $|\Delta a_1|$ to $|\Delta\hmsl|$ is $23.2\times$ that of $u_{\text{old}}$. This short-range gain does not carry over to the climate. Substituting the closed-form vector into the full SFNO \wsp{} edit over three 2020 1-year rollouts keeps 365-day stability and still improves on Original (seasonal $T_{2\mathrm{m}}$ error $1.79 \to 1.06$\,K, violations $61.0 \to 35.7$), but relative to full \wsp{} annual seasonal $T_{2\mathrm{m}}$ error rises from $0.43$ to $1.06$\,K ($2.5\times$), Clim.\ Z500 from $423$ to $476$\,m$^2$/s$^2$, and diagnostic violations from $25.3$ to $35.7$. The closed-form solve fits exactly the two short-range scalars it is given and thereby gives up part of the annual consistency that the agent's direction $u'$, chosen while watching the free-running behaviour, retains.

The control also shows how much of the work the agent did before any fitting: the closed-form solver could be written down only after the LLM agent localized the defect to block~B1, identified the $\sin\phi$-weighted thermal dipole $a_1$, and isolated the coupled surface-pressure dipole $\hmsl$. Even with that decomposition given, optimizing the short-range criterion alone is not enough; a sound edit must also be judged on the long free run, as the controller's Tier~2 does.

\FloatBarrier

% ==============================================================================
\section{Discussion and Conclusion}
\label{sec:discussion}
% ==============================================================================

We have shown that physical errors in pretrained weather models can be reduced through targeted internal edits designed by LLM agents without backpropagation. The agents use physical diagnostics, linear probes, and controlled forward perturbations to determine where to intervene and how to construct the edits. Across SFNO, Pangu-Weather, and FourCastNet, these interventions improve long-term behavior while maintaining overall 5-day forecast skill.

The SFNO ablations clarify the importance of the edit structure. Under the same physical losses and short-horizon backpropagation, generic adapters are unreliable, diverging or trading short-range skill for stability depending on their development years, whereas the structure identified by the agents supports stable year-long rollouts. Once the intervention site and physical targets are specified, a closed-form solver further reduces the short-range pressure side effect of the temperature correction, but is less consistent over the year. These results support the LLM's role in diagnosing physical errors and designing interventions that remain stable over year-long rollouts.

The corrections remain incomplete. FourCastNet's mean stable rollout reaches 101.6 days on held-out 2020 data, while SFNO retains an Antarctic cold bias and a winter humidity trade-off. The experiments address a small set of physical errors, and the computational cost and interactions among edits remain to be assessed as more errors are targeted. Incorporating these interventions during training is a further direction that requires separate evaluation.

% ==============================================================================
\bibliographystyle{unsrtnat}
\bibliography{references}

% ==============================================================================
\clearpage
\appendix
\section{Algorithm and SFNO Mechanistic Anatomy}
\label{app:algo_anatomy}
% ==============================================================================

\newcounter{alg}
\renewcommand{\thealg}{\arabic{alg}}
\begin{center}
\refstepcounter{alg}\label{alg:wsp}
\footnotesize
\begin{tabular}{p{0.96\textwidth}}
\toprule
\textbf{Algorithm \thealg: Physics-Guided Mechanistic Weight Editing (\wsp{}) Closed Loop}\\
\midrule
\textbf{Require:} Frozen pretrained model $f_\Theta$; ERA5 calibration ($1990\text{--}2018$) and development ($2017\text{--}2018$) splits; held-out split ($2020$) kept outside the agents' sandboxes; forward-pass budget $B$ per role stated in the prompts; $R$ rounds.\\
\textbf{Initialize:} Reference model $\mathcal{M}^* \leftarrow \emptyset$; run immutable evaluator on $f_\Theta$ (dev split) to obtain baseline scorecard $S^*$.\\
\textbf{For} round $r = 1, \dots, R$ \textbf{do}:\\
\quad 1. \textbf{Teacher:} Read summary scorecard $S^*$ and emit Task Card $\tau_r$ prioritizing physical mismatches.\\
\quad 2. \textbf{Parallel Isolated Students:} Starting independently from $\mathcal{M}^*$ and $\tau_r$ under forward budget $B$ with zero autograd:\\
\qquad (a) Probe internal activations $h_\ell$ on calibration/dev states to localize candidate block(s) and linear readouts.\\
\qquad (b) Run controlled 1-step forward perturbations to solve decoupled write-backs via Eq.~\eqref{eq:probe_cls}.\\
\qquad (c) Submit candidate builder script $\mathcal{M}_{r,s} \in \mathcal{A}$ (Eqs.~\eqref{eq:edited_op}--\eqref{eq:admissible}).\\
\quad 3. \textbf{Python Controller:} For each submitted $\mathcal{M}_{r,s}$, run two-tier deterministic screening:\\
\qquad (a) \emph{Tier~1:} Verify $\mathcal{M}_{r,s} \in \mathcal{A}$, constant-twin filter $\eta_{\mathrm{twin}} \le 0.5$ (Eq.~\eqref{eq:twin}), and day-5 non-regression of $\bar{\rho}_5$ against $\mathcal{M}^*$ (one-sided block bootstrap).\\
\qquad (b) \emph{Tier~2:} Run 4-member 1-year rollout; evaluate stability and 190 climate diagnostics ($T$ via Eq.~\eqref{eq:era5_z}) with the exact permutation rank-sum test (Eq.~\eqref{eq:ranksum}) against $\mathcal{M}^*$; retain if the primary criterion or $\bar{\rho}_5$ is significantly better and no guard is significantly worse.\\
\quad 4. \textbf{Promote Best Edit:} Among the round's retained edits, the one that beats most others under the same rule becomes $\mathcal{M}^*$; pass its scorecard $S^*$ to round $r+1$.\\
\textbf{Output:} Freeze $\mathcal{M}^*$; evaluate on held-out $2020$ alongside Original and gradient fine-tuning baselines.\\
\bottomrule
\end{tabular}
\end{center}

\begin{figure}[h]
    \centering
    \includegraphics[width=0.96\textwidth]{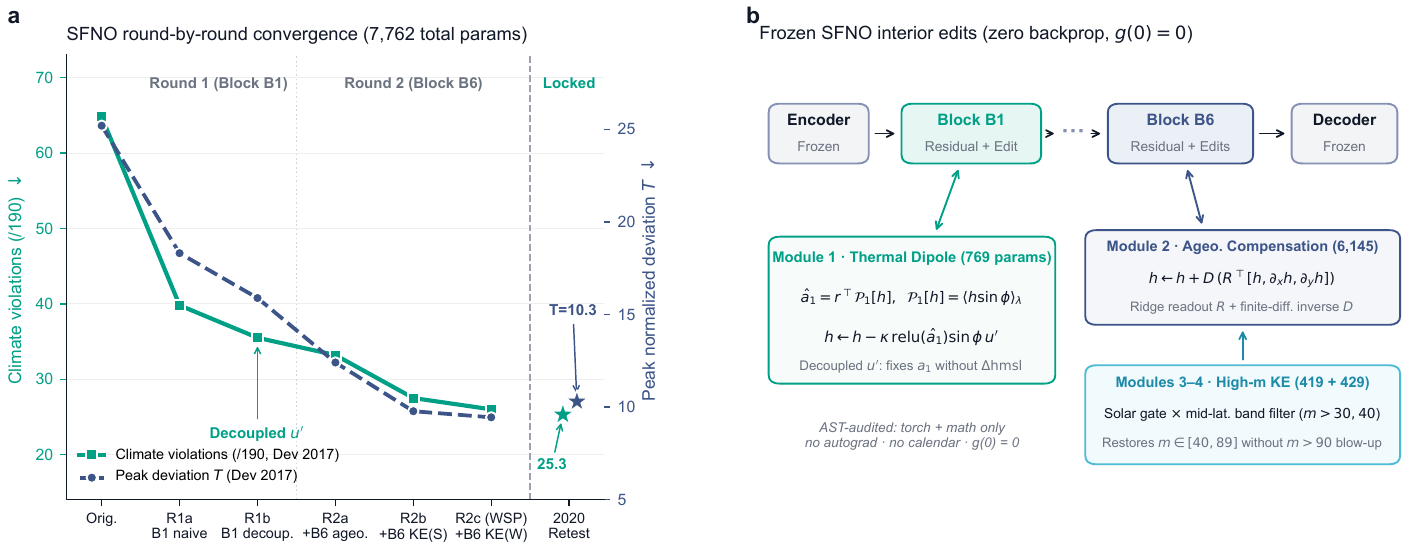}
    \caption{\textbf{SFNO round-by-round physical convergence and interior module anatomy.} \textbf{(a)}~Across Rounds~1--2, solving a single physical defect per turn drives climate violations monotonically down from $64.8 \to 26.0$ (Dev~2017) and $25.3$ (Held-out~2020), while decoupling $u^\prime$ in Round~1b removes the surface-pressure side effect without touching short-range skill. \textbf{(b)}~Exact dataflow of the four AST-audited, zero-backpropagation modules ($7,762$ total parameters) inserted inside frozen blocks~B1 and~B6; verbatim Block~B1 code is shown below.}
    \label{fig:app_sfno_anatomy}
\end{figure}

\begin{figure}[h]
\centering
\footnotesize
\begin{tabular}{p{0.96\textwidth}}
\toprule
\textbf{Verbatim SFNO Block~B1 Module Synthesized by Student~B (\texttt{Sb2\_03/make\_candidate.py}, 769 parameters, $g(0)=0$):}\\
\midrule
\texttt{def g(h, p, info):} \\
\texttt{\quad n = h.shape[-2]; j = torch.arange(n, device=h.device, dtype=h.dtype)} \\
\texttt{\quad th = math.pi * (4.0 * j + 3.0) / (4.0 * n + 2.0); s = torch.cos(th); w = torch.sin(th); w = w / w.sum()} \\
\texttt{\quad proj = (h.mean(-1) * (w * s)).sum(-1) \quad \# zonal + Gauss-Legendre P1 projection} \\
\texttt{\quad a1 = (proj * p['r']).sum(-1) \quad\quad\quad\quad\quad\quad\;\; \# linear ridge readout r (384 params)} \\
\texttt{\quad out = -p['kappa'] * torch.relu(a1)[:, None, None, None] * p['u'][None, :, None, None] * s[None, None, :, None]} \\
\texttt{\quad return out.expand\_as(h) \quad\quad\quad\quad\quad\quad\quad\quad\quad\; \# decoupled write-back u' (384 params) + scalar kappa} \\
\bottomrule
\end{tabular}
\end{figure}

% ==============================================================================
\clearpage
\section{Cross-Architecture Long-Horizon Diagnostics}
\label{app:details}
% ==============================================================================

\begin{figure}[h]
    \centering
    \includegraphics[width=\textwidth]{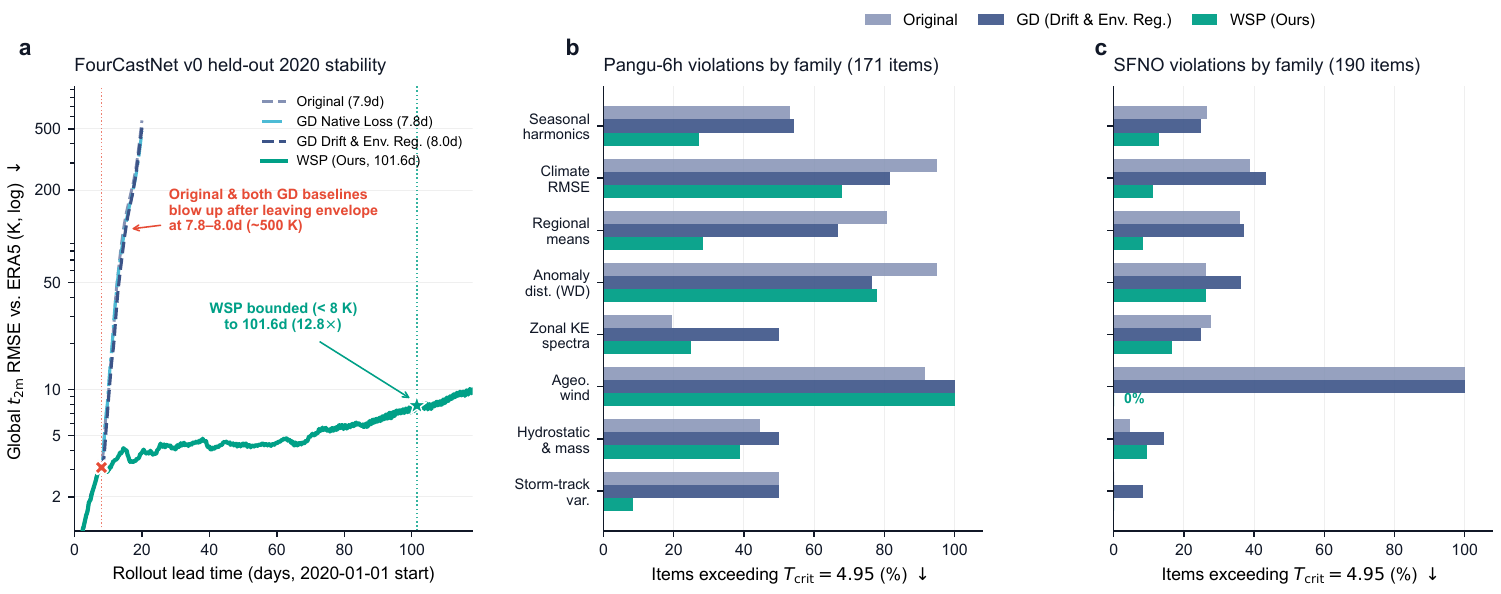}
    \caption{\textbf{Cross-architecture held-out 2020 long-horizon diagnostics across FourCastNet v0, Pangu-6h, and SFNO.} \textbf{(a)}~FourCastNet v0 3-member mean global $t_{2\mathrm{m}}$ RMSE trajectory on a log scale from \texttt{2020-01-01 00Z}: Original and both gradient baselines leave the physical data envelope at days $7.8\text{--}8.0$ and diverge toward $\sim 500$\,K by day~20, whereas \wsp{} remains bounded below $8$\,K for $101.6$ days, a $12.8\times$ extension. \textbf{(b--c)}~Held-out 2020 violation rates with $|z_i| > 4.95$ across eight canonical atmospheric-physics families for Pangu-6h over 171 items and SFNO over 190 items: \wsp{} eliminates all SFNO ageostrophic-wind violations from $100\%$ to $0\%$ and reduces seasonal-harmonic, climate-RMSE, and regional-mean violations on both architectures. On Pangu-6h it also cuts storm-track violations from $50\%$ to $8\%$ but slightly raises zonal-KE and ageostrophic-wind violations; on SFNO hydrostatic and mass violations rise from $4.8\%$ to $9.5\%$ (one to two items).}
    \label{fig:app_cross_arch}
\end{figure}

\begin{table}[h]
\centering
\caption{\textbf{Held-out 2020 complete 10-variable day-5 WeatherBench~2 RMSE breakdown} across 6 initialization times at 120\,h lead; FourCastNet v0 does not output \texttt{q500}.}
\label{tab:app_2020_10var}
\setlength{\tabcolsep}{3.4pt}
\footnotesize
\begin{tabular}{llcccccccccc}
\toprule
\textbf{Model} & \textbf{Method} & \textbf{z500} & \textbf{z850} & \textbf{t500} & \textbf{t850} & \textbf{q500} & \textbf{u500} & \textbf{v500} & \textbf{t2m} & \textbf{u10} & \textbf{v10} \\
& & (m$^2$/s$^2$) & (m$^2$/s$^2$) & (K) & (K) & (g/kg) & (m/s) & (m/s) & (K) & (m/s) & (m/s) \\
\midrule
\multirow{3}{*}{\textbf{SFNO}}
 & Original & $411.3$ & $302.1$ & $2.04$ & $2.33$ & $0.738$ & $5.77$ & $6.11$ & $1.92$ & $3.02$ & $3.13$ \\
 & \textbf{\wsp{} (Ours)} & $\best{392.1}$ & $\best{293.6}$ & $\best{2.01}$ & $\best{2.28}$ & $\best{0.737}$ & $\best{5.66}$ & $\best{5.94}$ & $\best{1.87}$ & $\best{2.96}$ & $\best{3.06}$ \\
 & Rel.\ change & $-4.7\%$ & $-2.8\%$ & $-1.6\%$ & $-2.4\%$ & $-0.2\%$ & $-2.0\%$ & $-2.9\%$ & $-2.8\%$ & $-1.7\%$ & $-2.3\%$ \\
\midrule
\multirow{3}{*}{\textbf{Pangu-6h}}
 & Original & $378.2$ & $\best{278.5}$ & $1.95$ & $2.15$ & $0.735$ & $5.35$ & $\best{5.67}$ & $1.87$ & $\best{2.86}$ & $\best{2.97}$ \\
 & \textbf{\wsp{} (Ours)} & $\best{376.1}$ & $278.7$ & $\best{1.93}$ & $\best{2.14}$ & $\best{0.733}$ & $\best{5.34}$ & $5.68$ & $\best{1.85}$ & $2.86$ & $2.98$ \\
 & Rel.\ change & $-0.6\%$ & $+0.1\%$ & $-1.0\%$ & $-0.5\%$ & $-0.3\%$ & $-0.0\%$ & $+0.1\%$ & $-0.9\%$ & $+0.1\%$ & $+0.1\%$ \\
\midrule
\multirow{3}{*}{\textbf{FCN v0}}
 & Original & $504.4$ & $358.5$ & $2.32$ & $\best{2.50}$ & --- & $6.75$ & $6.85$ & $1.84$ & $3.31$ & $3.41$ \\
 & \textbf{\wsp{} (Ours)} & $\best{498.5}$ & $\best{357.7}$ & $\best{2.30}$ & $2.51$ & --- & $\best{6.38}$ & $\best{6.67}$ & $\best{1.82}$ & $\best{3.26}$ & $\best{3.39}$ \\
 & Rel.\ change & $-1.2\%$ & $-0.2\%$ & $-0.9\%$ & $+0.1\%$ & --- & $-5.4\%$ & $-2.7\%$ & $-1.1\%$ & $-1.6\%$ & $-0.5\%$ \\
\bottomrule
\end{tabular}
\end{table}

\begin{table}[t!]
\centering
\caption{\textbf{Held-out 2020 stability monitoring and ERA5 $z$-score verification summary} (190 diagnostics for SFNO, 171 for Pangu-6h). Pangu-6h \wsp{} is the Round~2 edit (Section~\ref{sec:main_results}); per-member envelope-departure steps, lead time to first plausibility anomaly, plausibility bounds exceeded out of 40, and ERA5-standardized $z$-score statistics.}
\label{tab:app_controls}
\vspace{1mm}
\setlength{\tabcolsep}{4pt}
\footnotesize
\resizebox{\textwidth}{!}{%
\begin{tabular}{llcccccc}
\toprule
\textbf{Model} & \textbf{Method} & \textbf{5d Rel.\ RMSE $\downarrow$} & \textbf{Member Horizons (Steps / Days) $\uparrow$} & \textbf{First Anomaly (d) $\uparrow$} & \textbf{Bounds Exceed.\ (/40) $\downarrow$} & \textbf{Climate Viol.\ $\downarrow$} & \textbf{Peak Dev.\ $T$ $\downarrow$} \\
\midrule
\multirow{4}{*}{\textbf{SFNO}}
 & Original & $1.0000$ & Full (365.0d) & $45.7$ & $8.7$ & $61.0$ & $24.2$ \\
 & GD (Native Loss) & $0.9948$ & Full (365.0d) & $\best{89.8}$ & $\best{6.0}$ & $60.7$ & $24.2$ \\
 & GD (Drift \& Env.\ Reg.) & $0.9998$ & Full (365.0d) & $43.1$ & $7.7$ & $65.7$ & $23.2$ \\
 & \textbf{\wsp{} (Ours)} & $\best{0.9765}$ & Full (365.0d) & $30.5^\dagger$ & $\best{6.0}$ & $\best{25.3}$ \textbf{(-59\%)} & $\best{10.3}$ \textbf{(-57\%)} \\
\midrule
\multirow{4}{*}{\textbf{Pangu-6h}}
 & Original & $1.0000$ & Full (365.0d) & $15.5$ & $27.0$ & $121.0$ & $65.3$ \\
 & GD (Native Loss) & $1.0278$ & 1207 / 950 / 1460 (301.4d) & $8.0$ & $32.3$ & $124.0^*$ & $77.1^*$ \\
 & GD (Drift \& Env.\ Reg.) & $\best{0.9899}$ & Full (365.0d) & $29.5$ & $27.7$ & $113.0$ & $46.4$ \\
 & \textbf{\wsp{} (Ours)} & $0.9972$ & Full (365.0d) & $\best{90.8}$ & $\best{15.7}$ & $\best{77.0}$ \textbf{(-36\%)} & $\best{25.6}$ \textbf{(-61\%)} \\
\midrule
\multirow{4}{*}{\textbf{FCN v0}}
 & Original & $1.0000$ & $31.7$ steps ($7.9$d) & $11.3$ & $12.0$ & Diverged & --- \\
 & GD (Native Loss) & $1.0052$ & $31.0$ steps ($7.8$d) & $3.0$ & $10.3$ & Diverged & --- \\
 & GD (Drift \& Env.\ Reg.) & $1.0125$ & $32.0$ steps ($8.0$d) & $6.3$ & $11.7$ & Diverged & --- \\
 & \textbf{\wsp{} (Ours)} & $\best{0.9868}$ & $\best{406.3}$ steps ($\best{101.6}$\textbf{d}) & $\best{58.2}$ & $\best{8.3}$ & --- & --- \\
\bottomrule
\end{tabular}%
}
\vspace{1mm}
\begin{flushleft}
\footnotesize $^\dagger$On 2017 development data, SFNO \wsp{} delays the first stability anomaly from $66.4$ to $72.0$ days; on held-out 2020, 500\,hPa relative humidity crosses one range bound at step~122 due to winter high-wavenumber amplification, an effect shared by \structgd{} at steps~125--129. $^*$1 of 3 members completed 1 year. FCN v0 \wsp{} leaves the envelope within the year ($12.8\times$ later than Original), so no annual statistics are formed.
\end{flushleft}
\end{table}

\begin{table}[t!]
\centering
\caption{\textbf{Development-year 2017 summary across 4 ensemble members} for all three architectures.}
\label{tab:dev_2017}
\footnotesize
\resizebox{\textwidth}{!}{%
\begin{tabular}{llccccc}
\toprule
\textbf{Model} & \textbf{Method} & \textbf{5d Rel.\ RMSE $\downarrow$} & \textbf{Stable Horizon (d) $\uparrow$} & \textbf{First Anomaly (d) $\uparrow$} & \textbf{Bounds Exceed.\ (/40) $\downarrow$} & \textbf{Climate Viol.\ / Peak $T$ $\downarrow$} \\
\midrule
\multirow{4}{*}{\textbf{SFNO}}
 & Original & $1.0000$ & $365.0$ & $66.4$ & $7.75$ & $64.8$ / $25.2$ \\
 & GD (Native Loss) & --- & $365.0$ & $\best{83.1}$ & $\best{6.00}$ & $56.5$ / $21.4$ \\
 & GD (Drift \& Env.\ Reg.) & --- & $365.0$ & $77.1$ & $8.25$ & $63.8$ / $24.6$ \\
 & \textbf{\wsp{} (Ours)} & $\best{0.9914}$ & $365.0$ & $72.0$ & $6.25$ & $\best{26.0}$ / $\best{9.45}$ \\
\midrule
\multirow{4}{*}{\textbf{Pangu-6h}}
 & Original & $1.0000$ & $365.0$ & $14.0$ & $27.50$ & $125.5$ / $73.8$ \\
 & GD (Native Loss) & --- & $212.0$ ($848.0$ steps) & $5.3$ & $28.50$ & Diverged \\
 & GD (Drift \& Env.\ Reg.) & --- & $365.0$ & $28.3$ & $27.00$ & $110.5$ / $47.3$ \\
 & \textbf{\wsp{} (Ours)} & $\best{0.9936}$ & $365.0$ & $\best{38.4}$ & $\best{14.25}$ & $\best{79.3}$ / $\best{24.9}$ \\
\midrule
\multirow{4}{*}{\textbf{FCN v0}}
 & Original & $1.0000$ & $7.5$ ($30.0$ steps) & $7.3$ & $12.00$ & Diverged \\
 & GD (Native Loss) & --- & $7.3$ ($29.0$ steps) & $2.8$ & $11.50$ & Diverged \\
 & GD (Drift \& Env.\ Reg.) & --- & $8.3$ ($33.0$ steps) & $6.3$ & $13.00$ & Diverged \\
 & \textbf{\wsp{} (Ours)} & $\best{0.9720}$ & $\best{171.9}$ ($\best{687.5}$ steps) & $\best{61.4}$ & $24.75^*$ & --- \\
\bottomrule
\end{tabular}%
}
\vspace{1mm}
\begin{flushleft}
\footnotesize $^*$FCN v0 \wsp{} accumulates more range exceedances because it survives $22.9\times$ longer, reaching $171.9$ versus $7.5$ days; it leaves the envelope within the year, so no annual statistics are formed.
\end{flushleft}
\end{table}

\begin{table}[t!]
\centering
\caption{\textbf{Held-out 2020 results of the Sinkhorn optimal-transport attractor baseline}~\cite{jiang2023training}. All editable interior weights are fine-tuned to match a 14-dimensional physical summary distribution against seasonal ERA5 queues via debiased Sinkhorn optimal transport, with pushforward depth 120 for SFNO and Pangu-6h and 40 for FourCastNet v0. It was tuned on 2016--2017, whereas \wsp{} and the other gradient baselines use 2017--2018; all are tested on 2020. Columns as in Table~\ref{tab:main_2020}; Original and \wsp{} repeated for reference.}
\label{tab:app_sinkhorn}
\vspace{1mm}
\setlength{\tabcolsep}{3.6pt}
\footnotesize
\resizebox{\textwidth}{!}{%
\begin{tabular}{llccccccccc}
\toprule
\textbf{Model} & \textbf{Method} & \textbf{Z500} & \textbf{T850} & \textbf{T2m} & \textbf{Horizon} & \textbf{Clim.\ Z500} & \textbf{Clim.\ T2m} & \textbf{Seas.\ T2m} & \textbf{Anom.\ $W_1$} & \textbf{Storm-Track} \\
& & (m$^2$/s$^2$) & (K) & (K) & (Days) & (m$^2$/s$^2$) & (K) & (K) & (K) & (\%) \\
\midrule
\multirow{3}{*}{SFNO} & Original & $411.3$ & $2.33$ & $1.92$ & $365.0$ & $525.7$ & $2.77$ & $1.79$ & $0.164$ & $19.4$ \\
 & GD (Sinkhorn OT) & $407.3$ & $2.32$ & $1.91$ & $282.2^\dagger$ & $534.8^\dagger$ & $2.72^\dagger$ & $1.69^\dagger$ & $0.150^\dagger$ & $34.5^\dagger$ \\
 & \wsp{} & $392.1$ & $2.28$ & $1.87$ & $365.0$ & $423.4$ & $1.87$ & $0.43$ & $0.105$ & $14.3$ \\
\midrule
\multirow{3}{*}{Pangu-6h} & Original & $378.2$ & $2.15$ & $1.87$ & $365.0$ & $1441.0$ & $9.83$ & $6.24$ & $0.405$ & $138.7$ \\
 & GD (Sinkhorn OT) & $354.3$ & $1.96$ & $1.67$ & $365.0$ & $1519.6$ & $12.03$ & $7.39$ & $0.488$ & $107.3$ \\
 & \wsp{} & $376.1$ & $2.14$ & $1.85$ & $365.0$ & $655.4$ & $4.04$ & $2.12$ & $0.209$ & $21.0$ \\
\midrule
\multirow{3}{*}{FCN v0} & Original & $504.4$ & $2.50$ & $1.84$ & $7.9$ & Diverged & --- & --- & --- & --- \\
 & GD (Sinkhorn OT) & $505.3$ & $2.50$ & $1.82$ & $7.8$ & Diverged & --- & --- & --- & --- \\
 & \wsp{} & $498.5$ & $2.51$ & $1.82$ & $101.6$ & --- & --- & --- & --- & --- \\
\bottomrule
\end{tabular}%
}
\vspace{1mm}
\begin{flushleft}
\footnotesize $^\dagger$2 of 3 members completed 365 days (member 1 leaves the envelope at day 116.5); annual benchmarks average the 2 surviving members. In the format of Table~\ref{tab:app_controls}, Sinkhorn OT has day-5 relative RMSE $0.9910$ / $0.9289$ / $1.0039$ (SFNO / Pangu-6h / FCN v0), first anomaly $57.2$ / $2.5$ / $5.2$\,d, and $7.3$ / $29.0$ / $13.0$ bounds exceeded; SFNO $69.5$ violations with $T=22.2$, Pangu-6h $123.7$ with $T=83.3$. On SFNO it destabilizes one member before the year ends; on Pangu-6h it has the lowest day-5 RMSE of all methods but worsens every annual climate error except storm-track variance relative to Original.
\end{flushleft}
\end{table}

\paragraph{Reproducibility and Open-Source Release.}
We release the \texttt{wsp-anneal} package at \url{https://github.com/AGI-2030/WSP-Weather}, containing the controller, physics verification scorecard, static/runtime anti-shortcut audits, ERA5 data preparation scripts, baseline and ablation implementations with their grid drivers, the winning \texttt{make\_candidate.py} scripts under \texttt{candidates/}, archived held-out 2020 evaluation JSONs with a table reproduction script under \texttt{results/}, and unit tests that need no GPU (two of them need CPU PyTorch). The reported \wsp{} edits are \texttt{Sb2\_03} for SFNO, \texttt{Sb2\_02} for Pangu-6h (the Round~3 edit \texttt{Sa3\_01} frozen by the controller is released as well), and \texttt{Sb5\_01} for FourCastNet v0; agent details appear in Appendix~\ref{app:agent_details}. Held-out isolation in the \wsp{} runs is physical: the agents' sandboxes mount only the development export tree, which never contains 2020 data, and the code of both export trees is checked against the controller's digest (\texttt{codesnap}) before a run starts. The SFNO ablation scripts use the same development years as \wsp{} (2017--2018) and refuse to read 2016, 2019, 2021 and 2022.

% ==============================================================================
\section{Held-Out 2020 Weather-Field Case Study on SFNO}
\label{app:sfno_weather}
% ==============================================================================

\begin{figure}[h]
    \centering
    \includegraphics[width=\textwidth]{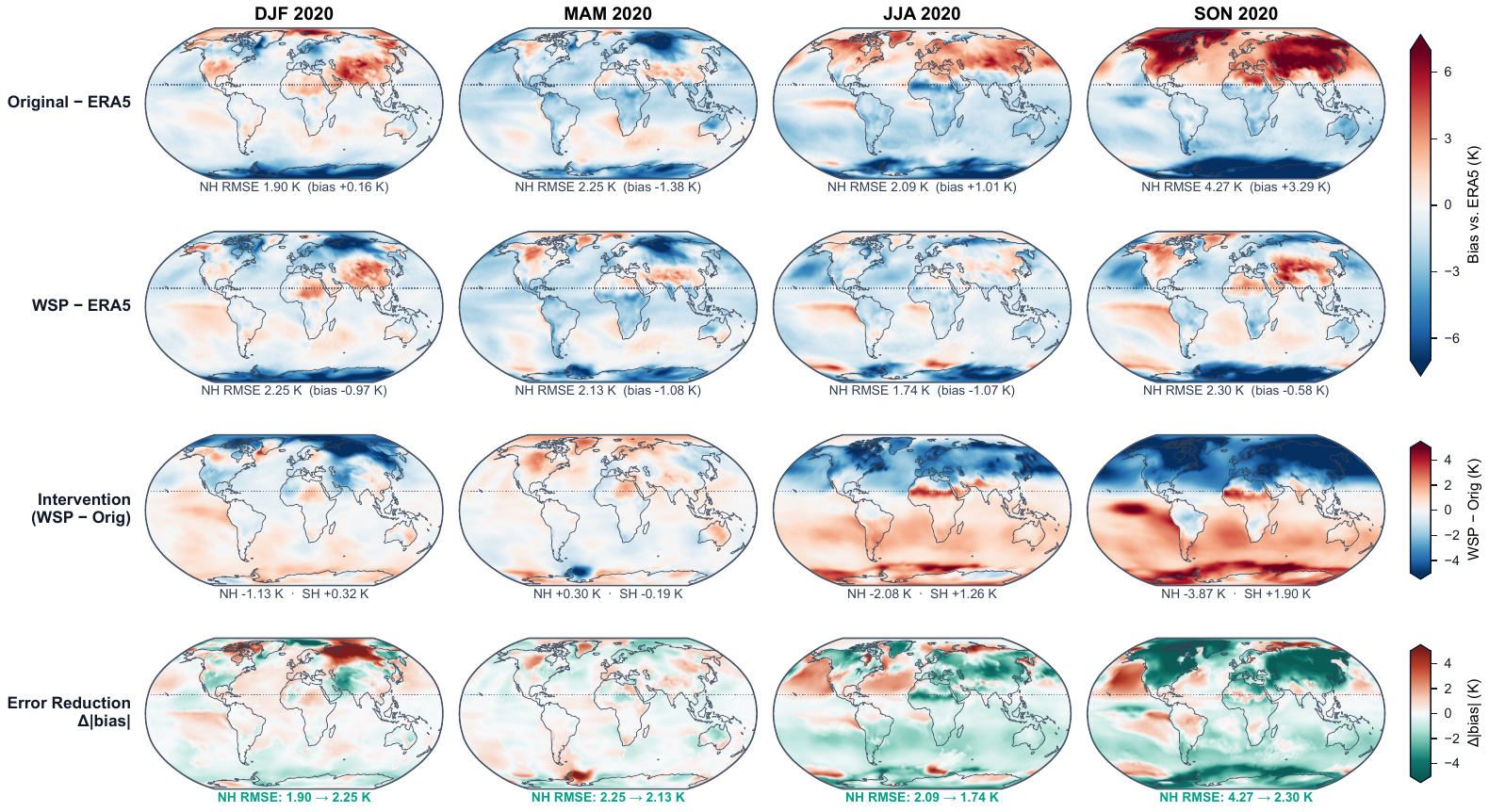}
    \caption{\textbf{Four-season held-out 2020 $t_{2\mathrm{m}}$ climatology and mechanistic decomposition on SFNO across 3 ensemble members in Robinson projection.} \textbf{Rows 1--2:} Signed seasonal bias against ERA5 for Original SFNO and \wsp{}. \textbf{Row 3:} Intervention difference $\mathrm{WSP}-\mathrm{Orig}$, isolating the $\sin\phi$-weighted hemispheric dipole induced by Block~B1 during warm and autumn seasons, with JJA means of $-2.08$\,K in NH and $+1.26$\,K in SH and SON means of $-3.87$\,K in NH and $+1.90$\,K in SH. \textbf{Row 4:} Error reduction $\Delta|\mathrm{bias}|$, where teal denotes reduced error relative to ERA5; SON NH spatial RMSE drops nearly in half from $4.27$ to $2.30$\,K, while a minor DJF northern Eurasian trade-off from $1.90$ to $2.25$\,K and the unedited Antarctic cold bias remain visible.}
    \label{fig:app_c1}
\end{figure}

\begin{figure}[h]
    \centering
    \includegraphics[width=\textwidth]{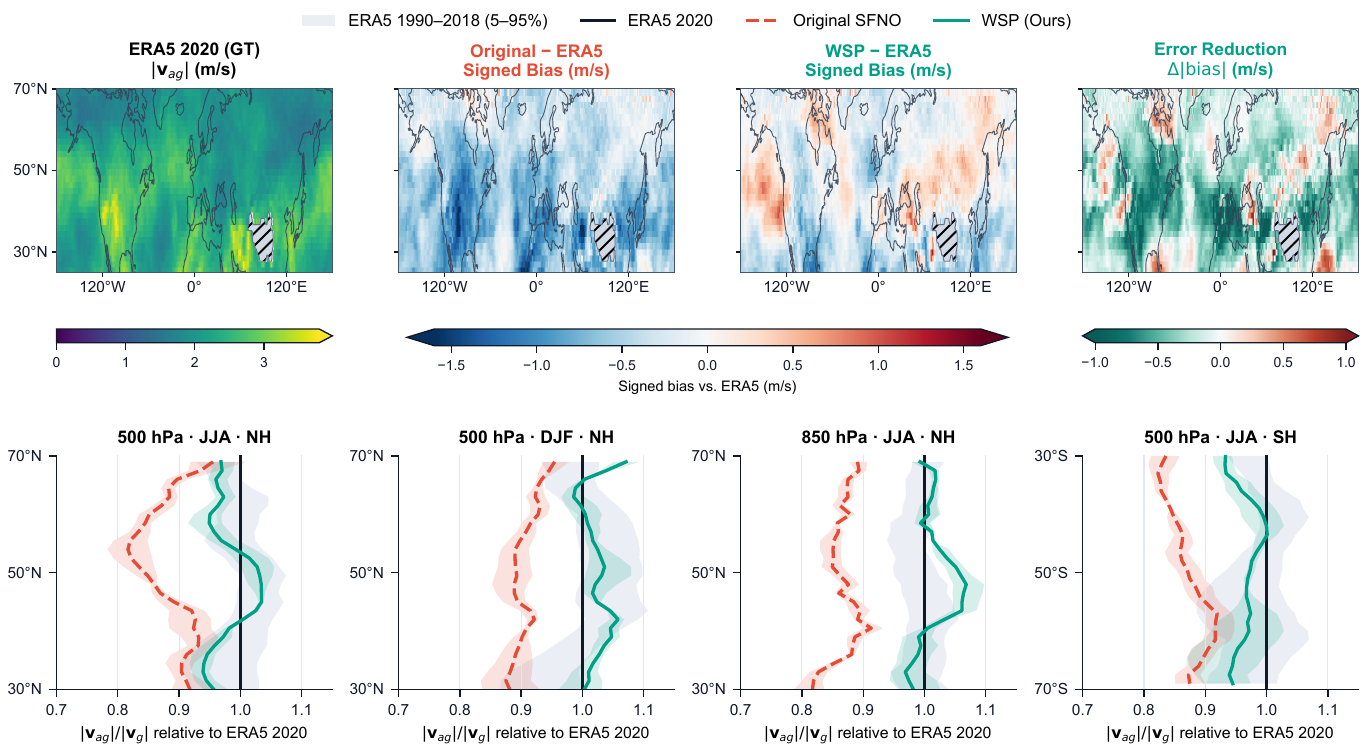}
    \caption{\textbf{Held-out 2020 ageostrophic circulation audit on SFNO across 3 ensemble members.} \textbf{Top row:} JJA 500\,hPa fields over $25^\circ\text{--}70^\circ$N with high orography $p_s<650$\,hPa hatched, showing ERA5 ground-truth magnitude on a sequential \texttt{viridis} scale, signed biases $\mathrm{Orig}-\mathrm{ERA5}$ and $\mathrm{WSP}-\mathrm{ERA5}$, and spatial error reduction $\Delta|\mathrm{bias}|$ across the North Pacific and North Atlantic storm tracks. \textbf{Bottom row:} Zonal profiles of the ageostrophic-to-geostrophic ratio $|\mathbf{v}_{ag}|/|\mathbf{v}_g|$ normalized by ERA5 2020 across 500\,hPa JJA NH, 500\,hPa DJF NH, 850\,hPa JJA NH, and 500\,hPa JJA SH; in all four regimes, \wsp{} returns Original SFNO into the 1990--2018 ERA5 interannual envelope.}
    \label{fig:app_c2}
\end{figure}

\begin{figure}[h]
    \centering
    \includegraphics[width=\textwidth]{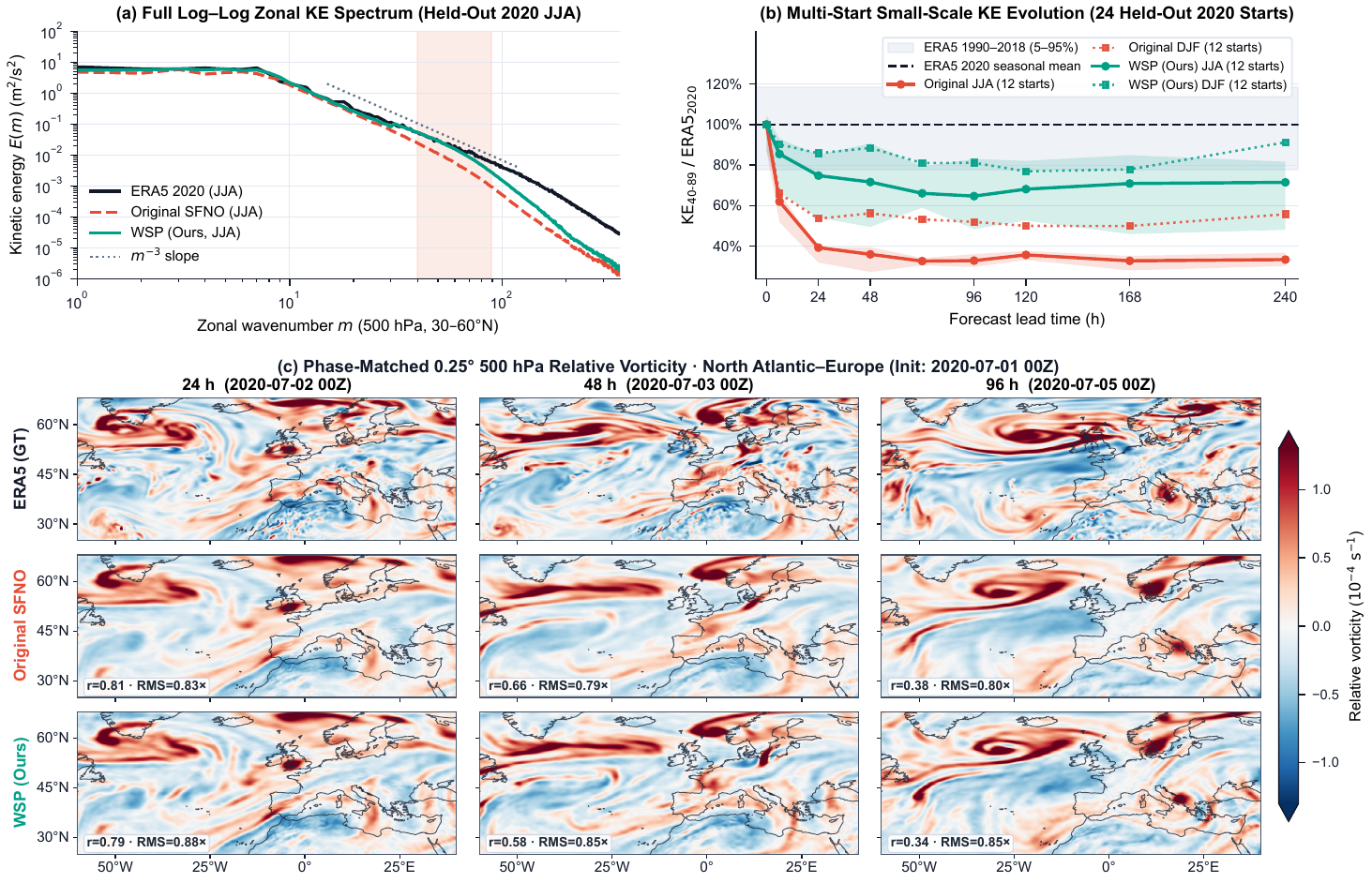}
    \caption{\textbf{Held-out 2020 small-scale dynamics and phase-matched $0.25^\circ$ synoptic vorticity.} (a)~Log--log 500\,hPa zonal kinetic-energy spectrum for $m=1\dots 360$ in JJA 2020 across 3 members with an $m^{-3}$ reference slope, confirming restoration over target wavenumbers $40\text{--}89$ without high-$m$ noise blow-up. (b)~Evolution of $\ke_{40\text{-}89}/\mathrm{ERA5}_{2020}$ from 0 to 240\,h averaged over 12 JJA and 12 DJF 2020 starts, with shaded interquartile range against the 1990--2018 ERA5 envelope. (c)~Phase-matched $0.25^\circ$ 500\,hPa relative vorticity over the North Atlantic--Europe sector spanning $60^\circ\text{W}\text{--}40^\circ\text{E}$ and $25^\circ\text{--}68^\circ$N initialized \texttt{2020-07-01 00Z} alongside contemporaneous ERA5 ground truth at 24\,h, 48\,h, and 96\,h. Consistent with the classic sharpness--blur double-penalty trade-off, \wsp{} restores sharper frontal and mesoscale vorticity amplitude at $0.85\text{--}0.88\times$ ERA5 RMS versus $0.79\text{--}0.83\times$ for Original, while its pattern correlation with ERA5 is slightly lower at every lead ($r = 0.79/0.58/0.34$ versus $0.81/0.66/0.38$ at 24/48/96\,h); sharper fields are penalized more for phase errors, and the 10-variable day-5 RMSE still improves.}
    \label{fig:app_c3}
\end{figure}

To provide spatial transparency beyond summary statistics, Figures~\ref{fig:app_c1}--\ref{fig:app_c3} present the held-out 2020 weather-field audit comparing ERA5 ground truth, Original SFNO, and \wsp{} across all four seasons, 500 and 850\,hPa levels, both hemispheres, and phase-matched $0.25^\circ$ synoptic forecasts.

% ==============================================================================
\clearpage
\section{Agent Implementation, Prompts, Interaction Trace, and Synthesized Candidates}
\label{app:agent_details}
% ==============================================================================

\subsection{Sandbox Execution and Compute Budgets}
All three formal \wsp{} runs execute identical controller code (\texttt{anneal/controller.py}) and sandbox isolation rules:
\begin{itemize}\setlength{\itemsep}{1pt}\setlength{\topsep}{2pt}
    \item \textbf{Isolated Sandbox.} Each Teacher and Student turn runs as a stateless command-line session inside a network-disconnected Linux \texttt{bubblewrap} (\texttt{bwrap}) container with external web-search and fetch tools disabled, ensuring that agents interact exclusively with mounted development states and read-only scorecard scripts.
    \item \textbf{Round Schedule and Budgets.} Each run is capped at $R_{\max}=5$ rounds and $36$ wall-clock hours. The Teacher has up to $3$ turns per task card ($5$ in Round~1) and $120$ minutes of controller measurements per card. Each Student has up to $3$ candidate submissions per round and a budget of controller diagnostic measurements counted in minutes ($90$ for SFNO and FourCastNet v0, $120$ for Pangu-6h). The controller enforces these limits, the Student's per-round budget of $15{,}000$ model forward passes, and a cap of $400$ forward passes for each candidate build script (\texttt{make\_candidate.py}) during clean-room reconstruction on development states. The Teacher's forward budget of $15{,}000$ per round and the $5$\,GB workspace limit are stated in the prompts but not enforced by the controller.
    \item \textbf{Verification Schedule.} Controller Tier~1 evaluates $90$ short-range initialization times across 2017--2018 alongside static AST audits, the runtime $g(0)=0$ and small-input checks of Eq.~\eqref{eq:admissible}, and constant-twin screening ($\eta_{\mathrm{twin}} \le 0.5$). Tier~2 runs $4$-member 1-year ensembles from \texttt{2017-01-01 00Z} ($2$-member probes for Teacher diagnostic requests). The \texttt{2020} retest ($6$ short-range starts and $3$ 1-year ensemble members) runs after the run has ended, from the retest export tree, outside the agents' sandboxes.
\end{itemize}

\subsection{Verbatim System Prompts}
We reproduce verbatim the Teacher prompt (\path{anneal/prompts/card.md}) and Student prompt (\path{anneal/prompts/repair.md}) used identically across SFNO, Pangu-6h, and FourCastNet v0. The prompts prescribe no layer, physical equation, or edit form. Every role can read the model's adapter description (\path{anneal/adapters/<model>.md}), which lists the block structure, the editable sites with their activation shapes, and the editable parameters. Template placeholders (\texttt{\{GOAL\}}, \texttt{\{RULES\}}, budget counters) are filled from the generic gate rules in \texttt{anneal/rules.py} and the run configuration. Two short Teacher follow-up prompts, used when the controller returns requested readings (\path{card_readings.md}) or returns a turn with issues (\path{card_bounce.md}), are in the released code.

\begin{center}
\scriptsize
\begin{tabular}{p{0.96\textwidth}}
\toprule
\textbf{Verbatim Teacher Prompt (\texttt{anneal/prompts/card.md})}\\
\midrule
\texttt{You are the TEACHER of this run (round \{ROUND\}). \{GOAL\}} \\
\texttt{Read /workspace/README.md, /workspace/card/DISTANCE.md and /workspace/card/public/README.md (the unmodified model). \{SEED\_NOTE\} From round 2 on also /workspace/card/students/ (what the students submitted, what was measured, what they told you), /workspace/card/cards/ (your earlier cards) and /workspace/card/best/.} \\
\texttt{Your job: find out what is wrong with the current best version and where inside the network, and advise the two students, who each design a change alone. What to work on, and how, is yours to decide. You may run any diagnostics yourself and ask the controller for measurements (README, "Asking the controller to measure"). MEASUREMENTS: \{MEAS\_BUDGET\}} \\
\texttt{Write /workspace/taskcard.md, in any form. Both students get it read-only, with a copy of your /workspace/notes/ at /workspace/card/teacher\_notes/ (put the scripts and results the card relies on there, and refer to them by that path). The card is advice: every candidate is judged by the same rule. The repair is the students' work. Do not write a candidate for the students to copy, and do not prescribe directions, strengths or module code. Your notes go to them as they are: keep candidates you built for your own diagnosis out of /workspace/notes/, and report what such a candidate measured, not its code. \{RULES\}} \\
\texttt{LIMITS: keep /workspace below 5 GB (no full-resolution states or trajectories). Forwards this round: \{FWD\_USED\} of \{FWD\_BUDGET\} used. This turn ends after \{TURN\_MIN\} minutes; \{TURNS\_LEFT\} more turns for this card. Do not ask questions. End the turn with taskcard.md written, or with requests.json to get readings first.} \\
\midrule
\textbf{Verbatim Student Prompt (\texttt{anneal/prompts/repair.md})}\\
\midrule
\texttt{You are a STUDENT of this run (round \{ROUND\}, turn \{ITER\}). \{GOAL\}} \\
\texttt{Read /workspace/README.md, /workspace/card/DISTANCE.md, /workspace/card/taskcard.md (the teacher's advice; its notes and scripts are in /workspace/card/teacher\_notes/, unverified), /workspace/card/best/ (the current best version, if any), your /workspace/notes/ and /workspace/forge/state/ (the controller's readings of your requests and submissions).} \\
\texttt{Your job: change the inside of the network so that the best version comes closer to the gates. The design is yours; the card is advice, not a limit. Another student works alone from the same best version. Each turn is a new conversation: keep what you need in /workspace/notes/. Measure your candidate with its twin before submitting (`\{KIT\} panel candidate --short 6 --twin`).} \\
\texttt{End the turn in ONE of three ways: (a) /workspace/requests.json: a measurement by the controller, read at your next turn (\{REQ\_LEFT\} left this round). (b) a submission: /workspace/candidate/make\_candidate.py (the WHOLE change; to build on the best version start from /workspace/card/best/make\_candidate.py) and /workspace/record.json, written before the reading: \{"change": "what it changes and why it should move the gates", "expectation": "what you expect to be measured", "to\_teacher": "optional"\} (c) \{"exhausted": "why"\} in /workspace/record.json: nothing more to try this round.} \\
\texttt{\{RULES\}} \\
\texttt{A change that only improves one lucky member is not kept. A well-supported "this cannot be removed inside the network with these means, because ..." is a result too.} \\
\texttt{LIMITS: keep /workspace below 5 GB (no full-resolution states or trajectories). Submissions this round: \{SUB\_LEFT\} of \{SUB\_CAP\} left. Forwards this round: \{FWD\_USED\} of \{FWD\_BUDGET\} used (the controller's measurements do not count). This turn ends after \{TURN\_MIN\} minutes. Do not ask questions.} \\
\bottomrule
\end{tabular}
\end{center}

\subsection{Representative Teacher--Student--Controller Interaction Trace}
Rather than appending multi-megabyte raw CLI logs, we excerpt below the key verbatim artifacts from the formal SFNO run (complete \path{taskcard_r1.md} and \path{taskcard_r2.md} are included under \path{candidates/sfno_Sb2_03/}), illustrating how the Teacher localizes physical defects and how Student~B discovers pressure-dipole decoupling and calendar-free solar-declination gating. In the quotes, ``gate~3'' is the annual diagnostic criterion $T$ of Section~\ref{sec:method}; a candidate named \texttt{S}$x$$r$\texttt{\_}$nn$ is submission $nn$ of Student $x\in\{\mathrm{a},\mathrm{b}\}$ in round $r$; and \path{kept.jsonl} is the controller's log of retained candidates.

\begin{center}
\scriptsize
\begin{tabular}{p{0.96\textwidth}}
\toprule
\textbf{Verbatim Diagnostic Excerpts from the Formal SFNO Run}\\
\midrule
\textbf{1. Teacher Round~1 Task Card (\texttt{state/taskcard\_r1.md}):} \emph{``Defect A --- the seasonal cycle runs away. It sets gate 3 today (T = 23.6 .. 26.9). The surface temperature is the pacemaker... It is not the one-step bias on analyses (the free run drifts 10x slower), so a fixed offset is the wrong tool. It is a missing restoring of the seasonal mode $a_1 = 3\langle t_{2\mathrm{m}}\sin(\mathrm{lat})\rangle$... and only in the northern-summer half: one-step error of $a_1$ on analyses $= 0.047 + 0.0057\,a_1$\,K per step (zero at $a_1 = -8.3$). Defect B --- too little ageostrophic wind and small-scale energy. It sets gate 3 as soon as A is repaired... KE $k = 40\text{--}89$: $\times 0.68$ after 1 step, $\times 0.51$ at day 5; $|\mathrm{ageostrophic}|$ at 500\,hPa: $\times 0.85$ at day 5.''} \\[3pt]
\textbf{2. Student~B Round~1 Turn~2 Note (\texttt{state/proposals.jsonl}, \texttt{Sb1\_02}):} \emph{``The seasonal module's day-5 cost is a hemispheric surface-pressure dipole made by its shift direction (it is in the one-step response: per unit sin-lat shift along $u$, msl $-7.7$\,Pa, sp $-6.7$, z1000 $-5.6$ hemispheric coefficient). It can be removed by least squares over feature modes; with pressure weight 30 the dipole falls to $-1.3$\,Pa but the t850 response vanishes, so 3 is the compromise.''} \\[3pt]
\textbf{3. Student~B Round~2 Turn~1--2 Notes (\texttt{state/proposals.jsonl}, \texttt{Sb2\_01}--\texttt{Sb2\_02}):} \emph{``The ageostrophic gain works inside the network at B6 with one linear module ($\sim$6k params): readout of the output ageo wind from B6 plus injection directions from the measured Jacobian... The declination read-out (target $= 3\langle \mathrm{cosz}\sin\mathrm{lat}\rangle$ of input channel 73, which is $\sin(\mathrm{decl})$ exactly) is a clean way to gate summer-only terms without a date... A DJF version of the sharpening, gated on $d < -0.2$, is the obvious next step.''} \\[3pt]
\textbf{4. Controller Verification (retained-candidate log):} Retains \texttt{Sb1\_01} $\to$ \texttt{Sb1\_02} $\to$ \texttt{Sb1\_03} $\to$ \texttt{Sb2\_01} $\to$ \texttt{Sb2\_02} $\to$ \texttt{Sb2\_03} ($p_{\mathrm{perm}} \le 0.05$, $\eta_{\mathrm{twin}} \le 0.27$), driving 4-member 2017 violations from $64.8 \to 26.0$ ($T: 25.2 \to 9.45$) and locked 2020 violations from $61.0 \to 25.3$. \\
\bottomrule
\end{tabular}
\end{center}

\subsection{Synthesized Candidate Summary and Verbatim PyTorch Modules}
Table~\ref{tab:app_cand_summary} catalogs every internal edit synthesized in the final frozen checkpoints across all three architectures. All three candidates stay within the $5\times 10^4$ module-parameter cap of Eq.~\eqref{eq:admissible}, pass the static AST audit and the runtime checks, and calibrate all parameters via forward passes and closed-form linear algebra without backpropagation. Three properties deserve explicit mention. (i)~FourCastNet v0 uses $49{,}995$ module parameters, close to the cap; the cap does not count its $1{,}536$ interior bias edits $\Delta W$, and its B10 module embeds about 200 fitted constants, including a $6\times 16$ per-row ceiling table for the polar rows, as literals in the module source. (ii)~The second Pangu-6h module fits, on 96 development analyses, a ridge readout of the cosine and sine of the annual phase from band-mean upper-level activations, and stores the harmonic manifold of those analyses; at run time it reads the phase from the activations only, never from a timestamp, but it acts as a learned seasonal clock. (iii)~Because that module normalizes its readout by its amplitude, its output does not vanish smoothly with the input: $\|g(\epsilon h_0)\|_\infty$ is about $0.08$ for $\epsilon$ between $10^{-4}$ and $10^{-2}$ and falls to $10^{-9}$ only at $\epsilon = 10^{-6}$, where the small regularizer in the normalization dominates. It therefore passes the single-point test of Eq.~\eqref{eq:admissible} without being continuous at the origin in the sense that test is meant to approximate. Alongside SFNO's Block~B1 module already shown in Appendix~\ref{app:algo_anatomy}, we reproduce below the verbatim PyTorch \texttt{def g(h, p, info)} forward modules for SFNO Block~B6, Pangu-6h Block~\texttt{L0B1}, and FourCastNet v0 Blocks~\texttt{B5}, \texttt{B10}, and \texttt{B1..B10.mlp}; full \texttt{make\_candidate.py} build scripts are provided in \texttt{candidates/} of the released code.

\begin{table}[h]
\centering
\caption{\textbf{Complete structural inventory of winning \wsp{} candidates across SFNO, Pangu-6h, and FourCastNet v0.}}
\label{tab:app_cand_summary}
\vspace{1mm}
\setlength{\tabcolsep}{4pt}
\footnotesize
\resizebox{\textwidth}{!}{%
\begin{tabular}{lllrll}
\toprule
\textbf{Model (Ckpt)} & \textbf{Interior Site} & \textbf{Edit Form} & \textbf{Params} & \textbf{Calibration Method} & \textbf{Targeted Physical Mechanism} \\
\midrule
\multirow{4}{*}{\textbf{SFNO} (\texttt{Sb2\_03})}
 & \texttt{B1} (Block 1) & Residual $g_{\theta}$ & $769$ & Ridge readout + 4-state CLS & Warm-season $a_1$ restoring decoupled from $\hmsl$ dipole \\
 & \texttt{B6} (Block 6) & Residual $g_{\theta}$ & $6{,}145$ & Finite-diff.\ readout + Jacobian LS & Mid-latitude $20^\circ\text{--}86^\circ$ ageostrophic wind restoration \\
 & \texttt{B6} (Block 6) & Residual $g_{\theta}$ & $419$ & Ridge $\sin(\delta_\odot)$ readout + FFT & Summer NH ($50^\circ\text{N}\pm 25^\circ$) $m>30$ KE sharpening \\
 & \texttt{B6} (Block 6) & Residual $g_{\theta}$ & $429$ & Ridge $\sin(\delta_\odot)$ readout + FFT & Winter NH ($50^\circ\text{N}\pm 25^\circ$) $m>40$ KE sharpening \\
 & \multicolumn{2}{l}{\emph{SFNO total}} & $\mathbf{7{,}762}$ & \multicolumn{2}{l}{$0$ backbone weights modified; $4$ modules across $2$ spherical operator blocks} \\
\midrule
\multirow{3}{*}{\textbf{Pangu-6h} (\texttt{Sb2\_02})}
 & \texttt{L0B1} (3D Swin) & Residual $g_{\theta}$ & $18{,}438$ & Weighted ridge + 3-band LS & Global + 3-band ($\ge 20^\circ$N, TR, $\le 20^\circ$S) thermal/pressure restoring \\
 & \texttt{L0B1} (3D Swin) & Residual $g_{\theta}$ & $5{,}773$ & Ridge phase readout on $Z\in\{6,7\}$ & Upper-level seasonal phase and amplitude restoring (learned seasonal clock) \\
 & \multicolumn{2}{l}{\emph{Pangu-6h total}} & $\mathbf{24{,}211}$ & \multicolumn{2}{l}{$0$ backbone weights modified; $2$ modules inside 3D Swin layer \texttt{backbone.layers.0.blocks.1}} \\
\midrule
\multirow{4}{*}{\textbf{FCN v0} (\texttt{Sb5\_01})}
 & \texttt{B5} (AFNO Block 5) & Residual $g_{\theta}$ & $6{,}921$ & 9-mode readout subspace + FFT & $3\times 3$ grid-bump and $k\ge 46$ spectral de-aliasing \\
 & \texttt{B10} (AFNO Block 10) & Residual $g_{\theta}$ & $12{,}354$ & Dead-zone/polar envelope fit & Dead-zone bump damping, band-KE, and polar zonal-eddy ceiling \\
 & \texttt{B1..B10.mlp} ($\times 10$) & Residual $g_{\theta}$ & $30{,}720$ & Activation max envelope ($L>0$) & Per-channel upper ceiling $\min(h,L)-h$ preventing blow-up \\
 & \texttt{B0, B10 mlp.fc2} & $\Delta W$ (bias) & $1{,}536$ & Mean 1-step drift regression & Interior MLP bias drift balancing \\
 & \multicolumn{2}{l}{\emph{FCN v0 total}} & $\mathbf{49{,}995}$ & \multicolumn{2}{l}{Module params ($+1{,}536$ interior bias values); $12$ modules stabilizing $7.9\to 101.6$\,d rollout} \\
\bottomrule
\end{tabular}%
}
\end{table}

\begin{center}
\scriptsize
\begin{tabular}{p{0.96\textwidth}}
\toprule
\textbf{Verbatim PyTorch Forward Modules Synthesized Across SFNO, Pangu-6h, and FourCastNet v0}\\
\midrule
\textbf{SFNO Block~B6 Ageostrophic Module (6,145 params) \& Declination-Gated Spectral Module (419 / 429 params):} \\
\texttt{def g\_ageo(h, p, info): \quad \# site B6: finite-difference readout R [1152, 4] + calibrated response inverse D [4, 384]} \\
\texttt{\quad n = h.shape[-2]; th = math.pi * (4.0 * torch.arange(n, device=h.device, dtype=h.dtype) + 3.0) / (4.0 * n + 2.0)} \\
\texttt{\quad lat = torch.rad2deg(torch.asin(torch.cos(th))); tap = ((lat.abs()-20.0)/10.0).clamp(0,1) * ((86.0-lat.abs())/6.0).clamp(0,1)} \\
\texttt{\quad x = h[0]; dx = (torch.roll(x, -1, -1) - torch.roll(x, 1, -1)) * 0.5; dy = torch.zeros\_like(x); dy[:, 1:-1] = (x[:, :-2] - x[:, 2:]) * 0.5} \\
\texttt{\quad a = torch.einsum('kc,khw->chw', p['R'], torch.cat([x, dx, dy], 0))} \\
\texttt{\quad return (p['eps'] * torch.einsum('ck,chw->khw', p['D'], a) * tap[None, :, None])[None]} \\[2pt]
\texttt{def g\_ke\_sharpen(h, p, info): \quad \# site B6: internal sin(decl) readout r (384) gates m > mcut high-pass amplification} \\
\texttt{\quad n = h.shape[-2]; th = math.pi * (4.0 * torch.arange(n, device=h.device, dtype=h.dtype) + 3.0) / (4.0 * n + 2.0)} \\
\texttt{\quad s = torch.cos(th); w = torch.sin(th); w = w / w.sum(); lat = 90.0 - th * (180.0 / math.pi)} \\
\texttt{\quad prof = torch.clamp(1.0 - ((lat - p['lat0']) / 25.0) ** 2, min=0.0); d = ((h.mean(-1) * (w * s)).sum(-1) * p['r']).sum(-1)} \\
\texttt{\quad gate = torch.clamp((p['sgn'] * d - p['d0']) / p['ds'], min=0.0, max=1.0); m = int(p['mcut'].shape[0])} \\
\texttt{\quad F = torch.fft.rfft(h, dim=-1); F = torch.cat([F[..., :m + 1], torch.zeros\_like(F[..., m + 1:])], -1)} \\
\texttt{\quad return (p['eps'] * gate)[:, None, None, None] * prof[None, None, :, None] * (h - torch.fft.irfft(F, n=h.shape[-1], dim=-1))} \\
\midrule
\textbf{Pangu-6h Block~\texttt{L0B1} Global + 3-Band Thermal \& Pressure Drift-Restoring Module (18,438 params, paired with the 5,773-param seasonal-phase module):} \\
\texttt{def g\_pangu\_l0b1(h, p, info): \quad \# site L0B1 (Z=8, H=181, W=360, C=192): global + NH/TR/SH smooth-mask restoring} \\
\texttt{\quad Z, H, W = info['zhw']; C = h.shape[-1]; hh = h.reshape(Z, H, W, C)} \\
\texttt{\quad lat = torch.linspace(90.0, -90.0, H, device=h.device, dtype=h.dtype); w = torch.cos(lat * (math.pi / 180.0)).clamp(min=0.0)} \\
\texttt{\quad zm = hh.mean(2); m = (zm * (w / w.sum())[None, :, None]).sum(1)} \\
\texttt{\quad corr = (-p['alpha'][0] * (m * p['c']).sum()) * p['d'] - ((p['beta'] * (m[None] * p['cr']).sum((1, 2)))[:, None, None] * p['u']).sum(0)} \\
\texttt{\quad out = corr[:, None, :].expand(Z, H, C); s1 = torch.sigmoid((lat - 20.0) / 4.0); s3 = torch.sigmoid((-20.0 - lat) / 4.0)} \\
\texttt{\quad masks = [s1, 1.0 - s1 - s3, s3]; hard = [(lat >= 20.0), (lat.abs() < 20.0), (lat <= -20.0)]} \\
\texttt{\quad for b in range(3):} \\
\texttt{\quad\quad wb = w * hard[b].to(h.dtype); ab = ((zm * (wb / wb.sum())[None, :, None]).sum(1) * p['cb'][b]).sum()} \\
\texttt{\quad\quad out = out + (-p['betab'][b] * ab) * p['ub'][b][:, None, :] * masks[b][None, :, None]} \\
\texttt{\quad return (hh * 0.0 + out[:, :, None, :]).reshape(h.shape)} \\
\bottomrule
\end{tabular}
\end{center}

\begin{center}
\scriptsize
\begin{tabular}{p{0.96\textwidth}}
\toprule
\textbf{FourCastNet v0 Block~\texttt{B5} De-Aliasing Module (6,921 params), \texttt{B1..B10.mlp} Ceiling, \& \texttt{B10} Polar Zonal-Eddy Guard (12,354 params):} \\
\texttt{def g\_fcn\_b5(h, p, info): \quad \# site B5: 9-mode subspace Q [768, 9], 3x3 grid-bump + k>=46 spectral damping} \\
\texttt{\quad a = torch.einsum('bijc,ck->bijk', h, p['Q']); s3 = a + torch.cat([a[:, :1], a[:, :-1]], 1) + torch.cat([a[:, 1:], a[:, -1:]], 1)} \\
\texttt{\quad bump = a - (s3 + torch.roll(s3, 1, 2) + torch.roll(s3, -1, 2) - a) / 8.0} \\
\texttt{\quad R = torch.fft.rfft(a[..., 8:9], dim=2); k = torch.arange(R.shape[2], device=h.device)} \\
\texttt{\quad hk = torch.fft.irfft(R * (k >= 46).to(R.dtype)[None, None, :, None], n=a.shape[2], dim=2)} \\
\texttt{\quad return -torch.einsum('bijk,ck->bijc', p['alpha'] * bump, p['Q']) - 0.02 * hk * p['Q'][:, 8]} \\[2pt]
\texttt{def g\_fcn\_mlp\_ceil(h, p, info): return torch.minimum(h, p['L']) - h \quad \# sites B1.mlp..B10.mlp (L > 0 => g(0) = 0)} \\
\texttt{\# At site B10, dead-zone bump damping ex = bump - clamp(bump, -tau, tau) is paired with polar zonal-eddy ceiling (rows 0..2, 87..89):} \\
\texttt{\# de = a[:, rows\_e] - a[:, rows\_e].mean(2, keepdim=True); fe = relu(1 - ceil / rms(de)); out -= einsum('brjk,ck->brjc', fe * de, Q)} \\
\bottomrule
\end{tabular}
\end{center}

\end{document}